\documentclass{article}
\usepackage{iclr2027_conference,times}
\usepackage{graphicx}
\usepackage{placeins}
\usepackage{amsmath,amssymb}
\usepackage{booktabs,multirow,tabularx,xltabular}
\usepackage{xcolor}
\usepackage{subcaption}
\usepackage[hyphens]{url}
\usepackage{hyperref}
\newcommand{\rev}[1]{#1}
\DeclareCaptionFont{revblue}{}
\newcommand{\revtable}{}
\let\cite\citep
\iclrfinalcopy

\title{Where Precision Matters: Selection-Regret Learning for Quantized SAM 2}

\author{%
Jaein Lee$^{1}$,
YoungJoon Yoo$^{1,2}$\thanks{Corresponding author.}\\
$^{1}$Department of Artificial Intelligence,
Chung-Ang University, Seoul, Korea\\
$^{2}$SNUAILAB Co., Ltd., Seoul, Korea\\
{\ttfamily\small \{jane10000,yjyoo3312\}@cau.ac.kr}
}

\begin{document}

\maketitle

\begin{abstract}
Segment Anything Model 2 (SAM 2) generates multiple mask candidates for each prompt and selects one using its predicted-IoU head, but existing quantization objectives evaluate candidates independently and do not protect this selection process. 
We propose a mixed-precision quantization method that jointly learns the weights and a bit width for every layer, together with a teacher-relative selection-regret objective that penalizes only the additional mask quality forfeited by the quantized selector beyond its full-precision teacher. 
A controlled precision sweep over video propagation units shows that hard selection accuracy degrades significantly already at eight bits, even when candidate quality remains within half a percent of full precision, and that the damage increases with propagation depth. 
Precision learned using only the segmentation loss concentrates around the same predicted-IoU interface, which two independent routes single out. 
At an average precision of $4.79$ bits, our method achieves $71.1$ SA-V $\mathcal{J}\&\mathcal{F}$ and $0.743$ COCO mIoU on SAM 2.1 Base+, whereas two mixed-precision baselines at the same budget preserve COCO accuracy but fall below $2.4$ on video. 
At a matched budget, the regret objective raises candidate-set and selected-mask quality, each with a paired interval excluding zero.

\end{abstract}

\section{Introduction}
\label{sec:intro}

Segment Anything Model 2 (SAM 2)~\cite{ravi2024sam2} segments images and videos from simple prompts without task-specific training.
SAM 2 is widely used for annotation and tracking, and its Base+ variant has $80.9$M parameters at $323$ MB and processes every video frame with memory.
Quantization reduces this cost~\cite{han2015deep, fixed_lin_2015, cheng2017survey, jacob2018quantization, banner2019post, lowbit_choukroun_2019, kim2020frostnet, nagel2021white}, while mixed precision assigns different bit widths according to layer sensitivity~\cite{dong2020hawq, wang2019haq, yang2021fracbits}.
Below five bits the weights fit in under $50$ MB, but identifying precision-critical layers remains difficult.
SAM and SAM 2 methods use static calibration or fixed assignments~\cite{lv2024ptq4sam, liu2024pqsam, ranjan2025mix, farronato2025q, duan2026mix} without explaining what makes a layer precision-critical.

SAM 2 degrades sharply: six-bit execution remains usable, but four-bit execution collapses at two of three scales.
Its predicted-IoU head scores multiple mask candidates and returns the highest-scoring one.
In video, that mask also enters memory and conditions later frames, coupling candidate generation and selection to error propagation.

\begin{figure}[t]
    \centering
    \includegraphics[width=0.32\linewidth]{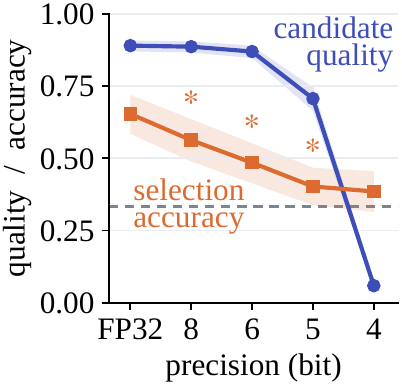}
    \hfill
    \includegraphics[width=0.32\linewidth]{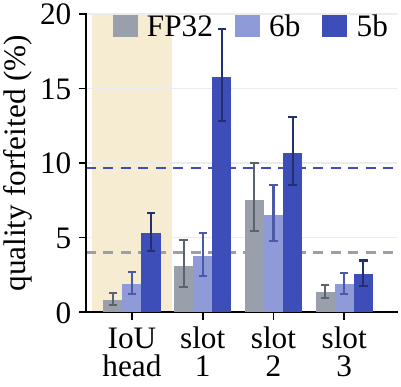}
    \hfill
    \includegraphics[width=0.32\linewidth]{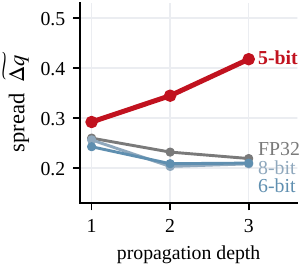}
    \caption{Selection degrades before the masks do.
    One fixed checkpoint at each precision on SA-V propagation frames, with bootstrap intervals.
    (a, left) Hard selection accuracy and oracle candidate quality, chance $1/3$, with asterisks on the accuracy curve where the paired drop from full precision excludes zero.
    (b, middle) Quality forfeited by the head and by each fixed slot at full precision, six bits, and five bits, with the uninformed policy dashed.
    The head forfeits the least at full precision and more than the best slot at five bits.
    (c, right) Candidate-quality separation, measured by the scale-free spread $\widetilde{\Delta q}$, against propagation depth on SA-V.
    As shown in the graph, the five-bit curve rises with depth, and the others do not.}
    \label{fig:intro}
    \label{fig:depth}
\end{figure}

Executing one fixed checkpoint at eight, six, five, and four bits shows that selection degrades before the masks do.
At eight bits, selection accuracy falls significantly while candidate quality remains within half a percent of full precision (Figure~\ref{fig:intro}a).
At six bits, the hit rate drops a quarter against a $2.3\%$ candidate-quality loss.
At five bits, candidate quality falls $21\%$ and selection errors cost six times as much.
One slot's forfeited quality rises from $3.1\%$ to $15.8\%$, the other two change by less than twofold, and their ordering changes (Figure~\ref{fig:intro}b).
Within trajectories, candidate separation grows with propagation depth while the full-precision control is flat (Figure~\ref{fig:depth}c).

These observations point at the predicted-IoU head, and testing the claim needs a learned allocation.

In this paper, we jointly learn layerwise bit widths and model weights, and supervise candidate selection with a teacher-relative selection-regret objective.
Continuous bit-width parameters control forward-pass quantization step sizes and are optimized with the weights under the segmentation loss.
Even without a candidate-comparison term, this loss yields a profile whose highest retained precision lies in the predicted-IoU head (Figure~\ref{fig:bit_map}), independently identifying the interface found by the controlled sweep.

This objective compares candidates rather than individual outputs.
We detach candidate qualities to prevent direct mask optimization through the quality measure, and define regret as the quality forfeited relative to the best available candidate.
Because the teacher can also select imperfectly, we penalize only the additional regret from quantization.
Gradients pass through the predicted-IoU pathway and shared decoder and quantization parameters, potentially changing both the selection and candidate set.
Our contributions are threefold.

\noindent\textbf{Selection degrades before the masks do.}
A controlled precision sweep over video propagation units puts hard selection accuracy significantly below full precision already at eight bits, with candidate quality still within half a percent, and the damage grows with propagation depth and falls on one decoder slot rather than spreading evenly.

\noindent\textbf{Two independent routes single out the same interface.}
\looseness=-1 The controlled sweep and a profile learned under the segmentation loss alone converge on the predicted-IoU readout, by routes that share no measurement.

\noindent\textbf{A selection-regret objective defined on the comparison rather than on a single output.}
At a matched budget the term raises the candidate mean and the selected-mask quality by $+0.05$, each with a paired interval excluding zero.

\section{Related Work}

\noindent\textbf{Quantization for SAM and SAM 2.}
Most prior work targets SAM with post-training quantization, where careful calibration supports 8-bit operation and later refinements push precision lower with activation clipping and sensitivity analysis~\cite{lv2024ptq4sam, liu2024pqsam, zhang2025ahcptq, zhang2025saqsam}, while a smaller line applies quantization-aware training to SAM-like models~\cite{lu2024}.
SAM 2 has received less attention, and recent studies use improved activation handling, post-training calibration, or mixed-precision allocation~\cite{farronato2025q, ijcai2025p204, duan2026mix}.
\looseness=-1 All report the accuracy following an allocation without saying what lost precision disturbs, and we ask instead what low precision does to the candidate set the decoder chooses among at every propagated frame.

\noindent\textbf{Mixed-precision quantization.}
Early methods estimate layer sensitivity with second-order approximations~\cite{dong2019hawq, dong2020hawq, yao2021hawq}, while hardware-aware formulations fold device constraints into a search or a learned policy~\cite{wang2019haq, mixed_uhlich_2019}.
Later work relaxes the discrete bit choice so that it can be optimized by gradient descent~\cite{wu2018mixed, gong2019differentiable, yang2021fracbits, relaxed_louizos_2018}, treats bit widths as parameters learned or pruned during training~\cite{bhalgat2020lsq+, bit_stock_2019, nikolic2024bitpruning}, derives an allocation from a learned notion of layer importance~\cite{tang2022mixed}, or applies the idea to SAM-style models~\cite{ranjan2025mix, lee2026elcqsam2}.
In each case the allocation is the deliverable.
We learn a profile the same way, relaxing the bit width and training under the task loss, but then use the profile as evidence rather than as the result, comparing the resulting interface against the interface found by a controlled precision sweep.

\noindent\textbf{Behavior-preserving objectives.}
Quantization-aware training often pairs an objective that preserves the behavior of a full-precision teacher rather than the task label alone.
Distillation transfers the teacher's soft outputs~\cite{hinton2015distilling}, an idea adapted to low-precision students~\cite{mishra2018apprentice, polino2018model, qkd_kim_2019} and extended to intermediate activations~\cite{heo2019knowledge}.
All of these preserve behavior defined pointwise, over a single output or feature map, whereas the decision SAM 2 makes at each propagated frame compares candidates, at a cost set by how far apart the candidates lie.
Work on Dice and IoU-calibrated segmentation reduces the same point by one level, showing that an argmax or a threshold over per-pixel scores is inconsistent with those metrics and that the decision rule must be derived from the metric itself~\cite{wang2026rankseg}.

\section{Methodology}
\label{sec:method}

\begin{figure*}[t]
    \centering
    \includegraphics[width=\linewidth]{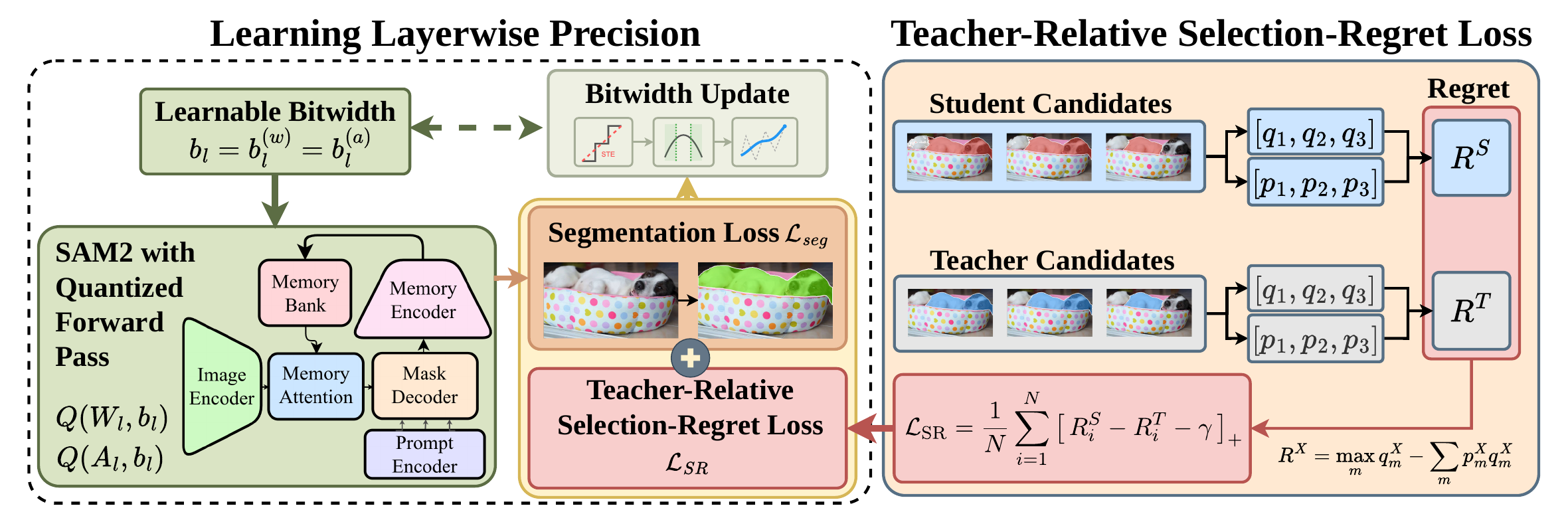}
    \caption{Overview of our proposed method.
    Left: a precision parameter per layer enters the quantized forward pass through the step size and is updated by the segmentation loss alongside the weights.
    Right: the student and a frozen full-precision teacher each score their own candidates, and $\mathcal{L}_{\mathrm{SR}}$ penalizes only the regret the student incurs beyond the teacher.}
    \label{fig:overview}
\end{figure*}

Figure~\ref{fig:overview} combines task-loss-driven layerwise precision learning with teacher-relative selection regret.
Continuous precision parameters enter through quantization step sizes, while detached candidate qualities restrict the regret gradient to the predicted-IoU pathway.

\subsection{Preliminaries}
\label{subsec:prelim}

\subsubsection{Quantization basics}
For a bit width $b$ and a clipping range $[-\alpha,\alpha]$, uniform symmetric quantization has step size $\Delta(b)=\alpha/(2^{b-1}-1)$ and fake quantization operator
\begin{equation}
Q(x;b)=\Delta(b)\cdot\mathrm{clip}\!\left(\Big\lfloor \tfrac{x}{\Delta(b)}\Big\rceil,\,-(2^{b-1}-1),\,2^{b-1}-1\right).
\label{eq:qsym}
\end{equation}
The rounding uses straight-through estimation during quantization-aware training and the clipping the identity gradient within the valid range.
The weights stay in floating point and are quantized only in the forward pass, so a trained checkpoint can be executed at any width, including none.

\subsubsection{Brief recap of SAM 2}
Standard SAM 2 combines a hierarchical encoder, multi-scale neck, prompt encoder, mask decoder, and temporal memory.
For one prompt, a shared decoder produces $M$ mask tokens and one IoU token.
The former yield $M$ candidate masks, while a three-layer predicted-IoU head maps the latter to $M$ scores $\mathbf{s}\in\mathbb{R}^{M}$.
The highest-scoring mask is returned and stored in video memory.
Predicted-overlap scoring is established~\cite{goldman2019precise}, while SAM 2 reads scores from one token and propagates the winner.

\subsection{Learning Layerwise Precision}
\label{subsec:diff_precision}

For each quantized layer $l$ we associate a continuous precision parameter $b_l$~\cite{lee2026elcqsam2}, entering the forward computation through the step size $\Delta(b_l)$.
That step size is differentiable in $b_l$,
\begin{equation}
\frac{\partial \Delta(b_l)}{\partial b_l}
= -\Delta(b_l)\,\ln 2\,\frac{2^{b_l-1}}{2^{b_l-1}-1},
\label{eq:ddelta_db}
\end{equation}
and strictly decreasing, so raising precision refines the grid and a gradient can reach $b_l$ through $\Delta$.
The quantized weights and activations of layer $l$ are $W_l^{(q)}=Q(W_l;b_l^{(w)})$ and $A_l^{(q)}=Q(A_l;b_l^{(a)})$.
For activation quantization, the clipping threshold is learned jointly with the network parameters~\cite{choi2018pact}.
In the simplest form, a layer shares one precision, $b_l^{(w)}=b_l^{(a)}=b_l$, although the formulation allows the two to differ.
We use the standard SAM 2 segmentation loss over the frames $t=1,\dots,T$ of a clip,
\begin{equation}
\mathcal{L}_{\mathrm{seg}} = \sum_t \left[ \lambda_f \mathcal{L}_{\mathrm{focal}}^t + \lambda_d \mathcal{L}_{\mathrm{dice}}^t + \lambda_{\mathrm{iou}} \mathcal{L}_{\mathrm{iou}}^t + \lambda_c \mathcal{L}_{\mathrm{class}}^t \right],
\label{eq:seg_loss}
\end{equation}
and straight-through estimation gives
\begin{equation}
\frac{\partial \mathcal{L}_{\mathrm{seg}}}{\partial W_l}\approx
\frac{\partial \mathcal{L}_{\mathrm{seg}}}{\partial W_l^{(q)}},
\qquad
\frac{\partial \mathcal{L}_{\mathrm{seg}}}{\partial b_l}\approx
\frac{\partial \mathcal{L}_{\mathrm{seg}}}{\partial Q}\cdot
\frac{\partial Q}{\partial \Delta}\cdot
\frac{\partial \Delta}{\partial b_l}.
\label{eq:grad_b}
\end{equation}
Weights and precision are updated together.
Where reducing precision at a layer barely moves the segmentation objective, the gradient pushes $b_l$ down.
Where a component is precision-critical, including output-facing heads, reducing $b_l$ raises the loss and the profile keeps that layer higher.

We add two standard stabilizers, since minibatch gradients on $b_l$ are noisy early in training and small changes in $b_l$ move the quantization grid, and can produce oscillatory updates or collapse in a few layers.
We clip each $b_l$ to a valid interval, keeping the grid well defined and confining the profile to a usable range.
We stabilize early precision updates with exponential moving-average smoothing and report the final precision parameters.
Neither device is specific to this setting, and neither encodes a module-specific allocation rule.

\subsection{Selection Cost in Quantized SAM 2}
\label{subsec:selection_cost}

Consider one \emph{propagation unit}, an object at a frame where SAM 2 extends an existing mask without a new point prompt, so that $M>1$ candidates are produced.
Let $\{Z_m\}_{m=1}^{M}$ be the candidate mask logits, $Y$ the ground-truth mask, and $\mathbf{s}\in\mathbb{R}^{M}$ the predicted-IoU scores.
The \emph{quality} $q_m$ of candidate $m$ is its soft IoU against $Y$ with no threshold on the logits,
\begin{equation}
q_m = \frac{\sum \sigma(Z_m)\odot Y + \varepsilon}
           {\sum \sigma(Z_m) + \sum Y - \sum \sigma(Z_m)\odot Y + \varepsilon}.
\label{eq:cand_quality}
\end{equation}
Here $\sigma$ is elementwise sigmoid, sums run over pixels, and larger $q_m\in[0,1]$ means candidate $m$ better agrees with $Y$.
We detach $\mathbf{q}$ to avoid training masks toward this measure, and define oracle quality as $Q_{\mathrm{oracle}}=\max_m q_m$.

At inference, $\hat m=\arg\max_m s_m$ obtains quality $q_{\hat m}$.
A differentiable distribution $\mathbf{p}$, with $p_m=\mathrm{softmax}(s_m/\tau)$ at temperature $\tau$, passes gradients to the scores and yields expected quality $Q_{\mathrm{sel}}=\sum_m p_m q_m$.
Soft and hard \emph{regret} measure quality forfeited relative to the oracle:
\begin{equation}
R = Q_{\mathrm{oracle}}-Q_{\mathrm{sel}},
\qquad
R^{\mathrm{hard}} = Q_{\mathrm{oracle}}-q_{\hat m} .
\label{eq:regret}
\end{equation}
The objective of the next subsection acts on $R$, while we report $R^{\mathrm{hard}}$, the quality a selection error costs at inference.
The \emph{candidate-quality spread} is $\Delta q=\max_m q_m-\min_m q_m$.
Because $\Delta q$ shrinks as candidates collapse toward a common low quality, we also use $\widetilde{\Delta q}=\Delta q/\sqrt{\bar q\,(1-\bar q)}$, with $\bar q=\tfrac1M\sum_m q_m$.
An increase in $R$ can reflect worse ranking ($\mathbf{p}$ moving off the oracle) or wider spread at fixed ranking.
We distinguish \emph{skill} using hard selection accuracy $\mathbf{1}[\hat m=\arg\max_m q_m]$, which has no spread term, and \emph{stakes} using $\widetilde{\Delta q}$.

Let $O$, $H$, and $\bar q$ denote evaluation-set mean oracle, obtained, and candidate quality.
Define \emph{opportunity spread} $S=O-\bar q$, \emph{selection gap} $G=O-H$, and \emph{normalized skill} $K=(H-\bar q)/S$.
$S$ compares an uninformed choice ($\bar q$) with the oracle ($O$), and $G$ is the average $R^{\mathrm{hard}}$.
$K$ is the share of $S$ captured, but its normalization lets $K$ change without a change in ordering.
By construction, $G=S(1-K)$, with $G$ the uncaptured opportunity.
$S$ uses oracle-minus-mean quality, whereas $\widetilde{\Delta q}$ compares the extremes.

Candidates differ in scale and fine-structure mass, and the sweep confirms uneven damage (Figure~\ref{fig:intro}b).
A fixed-slot policy always returns slot $j$ and is scored with the head's relative cost: mean forfeited quality divided by mean oracle quality.
An uninformed policy averages over the $M$ slots, while the best fixed slot is chosen globally rather than per unit.
From full precision to five bits, one slot's cost increases $5.1$ times and the others $1.4$ and $1.9$ times.
The worst full-precision slot is no longer worst at five bits, unlike uniform damage.
The head forfeits less than every fixed slot at full precision but more than the best at five bits.
Relative to the best slot, its cost is $0.603$ and $2.091$, with intervals $[0.403,0.800]$ and $[1.433,3.122]$.
At six bits they are level, $1.017$ with $[0.823,1.243]$, so the head's advantage narrows monotonically with precision.

The account makes a prediction the learned profile tests.
An allocation learned under the task loss, with no term scoring the comparison among candidates, should concentrate the allocated precision on the predicted-IoU head.
Until candidate quality collapses, the rising selection cost runs through normalized skill, whose interaction with spread is not separated by these measurements.
We therefore supervise the cost itself.
Differentiating spread through $\mathbf{q}$ would train masks toward the soft IoU of Eq.~\eqref{eq:cand_quality}, which detachment prevents.
Because full precision also incurs regret, we penalize only the excess introduced by quantization.

\subsection{Teacher-Relative Selection-Regret Objective}
\label{subsec:regret_obj}

We add a term that penalizes that excess in regret and nothing else, above a margin $\gamma$, zero unless stated, averaged over the $N$ eligible units in a batch.
For a propagation unit $i$, let $R^{S}_i$ and $R^{T}_i$ be the soft regret of Eq.~\eqref{eq:regret} for the quantized student and a frozen full-precision copy, both under the \emph{same} conditioning mask and with $R^{T}_i$ detached, giving
\begin{equation}
\mathcal{L}_{\mathrm{SR}}=\frac{1}{N}\sum_{i=1}^{N}
\big[\,R^{S}_i-R^{T}_i-\gamma\,\big]_+ .
\label{eq:sr_obj}
\end{equation}
Eligibility is restricted to mask-prompted propagation frames with no point prompt and $M>1$ present-object candidates, with teacher and student verified to share the conditioning mask.
Other frames contribute nothing.

With $\mathbf{q}$, $Q_{\mathrm{oracle}}$, and $R^{T}$ detached, $\mathcal{L}_{\mathrm{SR}}$ backpropagates only through the student's distribution $\mathbf{p}$, predicted-IoU head, and shared upstream decoder and quantization parameters.
Detaching $\mathbf{q}$ blocks direct mask gradients within a step, but shared parameters allow candidate generation to change across training (Table~\ref{tab:sr_probe}).
We combine the objectives with one fixed weight:
\begin{equation}
\mathcal{L}=\mathcal{L}_{\mathrm{seg}}+\lambda_{\mathrm{sr}}\,\mathcal{L}_{\mathrm{SR}}.
\label{eq:total_obj_regret}
\end{equation}
The segmentation loss scores each candidate on its own through its per-candidate IoU regression, and $\mathcal{L}_{\mathrm{SR}}$ adds the term defined on the comparison among the candidates.

\section{Experiments}
\label{sec:experiments}

\subsection{Experiment Settings}
\label{subsec:exp_settings}

We follow the SAM 2 protocol~\cite{ravi2024sam2} and train on a joint image and video stream.
The methods we train ourselves share initialization, training subset, prompts, and schedule, and differ only in how precision is assigned and, for our full model, in the regret term.
We adapt HAWQv2 and MixQSAM to our budget and run them on the same harness, but they assign precision from single-frame calibration.

\subsubsection{Datasets and Metrics}
\label{subsubsec:datasets_metrics}

Full-scale SAM 2 training uses SA-1B~\cite{kirillov2023segany} (11M images, 1B masks) and SA-V~\cite{ravi2024sam2} (51K videos, 643K masklets), which is impractical for repeated QAT.
We therefore perform low-data QAT by sampling \textbf{1{,}000 images} and \textbf{100 videos} from the first training split of SA-1B and SA-V, fixed across all methods.

\noindent\textbf{Video evaluation.}
We evaluate on the SA-V test split (150 videos).
We use the first frame's ground-truth mask as the prompt and report $\mathcal{J}\&\mathcal{F}$~\cite{Pont-Tuset2017The2D}.

\noindent\textbf{Image evaluation.}
We evaluate on COCO2017 validation~\cite{Lin2014MicrosoftCC} (5{,}000 images, 36{,}335 instances).
We report mIoU, using ground-truth bounding boxes as prompts.

\noindent\textbf{Candidate-selection diagnostic.}
A unit is a propagation frame with a present object, more than one candidate, and no point prompt, so its candidates come from memory alone.
One manifest of such units, from $49$ of the $100$ videos and shared by every checkpoint, carries every sweep row at a uniform width in place of the learned profile.
The units are not held out, and every comparison is paired within them.
We add the rank correlation $\tau_b$ between scores and quality over the units where it is defined at every reported precision, call candidates interchangeable at a smallest pairwise IoU of $0.95$, and bootstrap by trajectory cluster.

\subsection{Implementation}
\label{subsec:implementation}

\noindent\textbf{Experimental setup.}
We quantize the Tiny, Small, and Base+ variants of SAM 2.1 from their full-precision pretrained weights, leaving the topology unchanged and inserting fake-quantization modules at the convolution and linear operators of the image encoder, the memory attention, the memory encoder, the prompt encoder, and the mask decoder.
All layers start at $6$ bits and are clipped to $[2,8]$, and we report the parameter-weighted average of the final precision values as the operating point, continuous since $b_l$ is.
\rev{Appendix~\ref{subsec:supp_integer} gives its integer storage and its conversion to supported precision sets.}

\noindent\textbf{Baselines.}
We train MinMax QAT~\cite{jacob2018quantization} at fixed W6A6, W5A5, and W4A4, run PTQ at W4, and apply HAWQv2~\cite{dong2020hawq} and MixQSAM~\cite{ranjan2025mix} to SAM 2.
Numbers for Q-SAM2~\cite{farronato2025q} and MixQSAM2~\cite{duan2026mix} are quoted from their papers and not protocol-matched.

\noindent\textbf{Objective settings.}
The regret term of Eq.~\eqref{eq:total_obj_regret} is weighted at $\lambda_{\mathrm{sr}}=1.64$, the soft regret uses temperature $\tau=0.2$, and the margin of Eq.~\eqref{eq:sr_obj} is $\gamma=0$ throughout.
The training configuration is in the Appendix.

\noindent\textbf{System.}
We use PyTorch 2.6.0 with CUDA 11.8 on a single NVIDIA RTX A6000 48GB GPU, disable AMP, and train in FP32 so that gradients through the bit parameters stay stable.

\subsection{Segmentation Performance}
\label{subsec:main_results}

\begin{table*}[t]
\centering
\caption{Segmentation performance comparison. Bold marks our rows.}
\label{tab:main}

\renewcommand{\arraystretch}{1.00}
\setlength{\tabcolsep}{3.5pt}
{\small
\resizebox{\linewidth}{!}{%
\begin{tabular}{cllcc}
\toprule
\textbf{Models} & \textbf{Method} & \textbf{Bitwidth} &
\textbf{SA-V test ($\mathcal{J}\&\mathcal{F}$ $\uparrow$) ($\mathcal{J}, \mathcal{F}$)} &
\textbf{COCO2017 val (mIoU $\uparrow$)} \\
\midrule

\multirow{10}{*}{\shortstack[c]{SAM 2.1\\[1pt]Base+}}
& FP & FP32 & 77.67 (74.24, 81.10) & 0.7568 \\ %
& PTQ~\cite{jacob2018quantization} & W4 & 48.72 (46.46, 50.99) & 0.5757 \\ %
& \multirow{3}{*}{MinMax~\cite{jacob2018quantization}} & W6A6 & 59.97 (56.13, 63.80) & 0.7305 \\ %
&  & W5A5 & 55.06 (51.10, 59.01) & 0.7262 \\ %
&  & W4A4 & 41.97 (38.21, 45.72) & 0.5787 \\ %
& HAWQv2~\cite{dong2020hawq} & W4.80 (Avg.) & 2.14 (2.18, 2.09) & 0.7567 \\ %
& MixQSAM~\cite{ranjan2025mix} & W4.80 (Avg.) & 2.32 (1.80, 2.85) & 0.7549 \\ %
& Q-SAM2$^\dagger$~\cite{farronato2025q} & W2A4 & 64.30 (-, -) & 0.4940 \\
& MixQSAM2$^\dagger$~\cite{duan2026mix} & Avg-4 & 50.30 (-, -) & - \\
\cline{2-5}
& \textbf{Ours} & \textbf{W/A 4.79 (Avg.)} & \textbf{71.09 (67.35, 74.82)} & \textbf{0.7433} \\ %

\midrule

\multirow{9}{*}{\shortstack[c]{SAM 2.1\\[1pt]Small}}
& FP & FP32 & 76.92 (73.31, 80.52) & 0.7581 \\ %
& PTQ & W4 & 26.90 (27.01, 26.79) & 0.6020 \\ %
& \multirow{3}{*}{MinMax} & W6A6 & 74.97 (71.16, 78.79) & 0.7529 \\ %
&  & W5A5 & 73.68 (69.60, 77.77) & 0.7418 \\ %
&  & W4A4 & 73.25 (69.41, 77.09) & 0.7525 \\ %
& HAWQv2 & W4.80 (Avg.) & 25.33 (25.33, 25.33) & 0.7139 \\ %
& MixQSAM & W4.80 (Avg.) & 11.62 (11.49, 11.75) & 0.7217 \\ %
& Q-SAM2$^\dagger$ & W2A4 & 67.90 (-, -) & 0.4730 \\
\cline{2-5}
& \textbf{Ours} & \textbf{W/A 4.79 (Avg.)} & \textbf{73.62 (69.99, 77.26)} & \textbf{0.7469} \\ %

\midrule

\multirow{9}{*}{\shortstack[c]{SAM 2.1\\[1pt]Tiny}}
& FP & FP32 & 76.54 (73.02, 80.07) & 0.7662 \\ %
& PTQ & W4 & 31.33 (28.71, 33.95) & 0.6514 \\ %
& \multirow{3}{*}{MinMax} & W6A6 & 75.23 (71.36, 79.12) & 0.7600 \\ %
&  & W5A5 & 74.43 (70.56, 78.29) & 0.7636 \\ %
&  & W4A4 & 32.25 (29.68, 34.83) & 0.6112 \\ %
& HAWQv2 & W4.80 (Avg.) & 1.74 (1.66, 1.82) & 0.7257 \\ %
& MixQSAM & W4.80 (Avg.) & 2.79 (1.54, 4.04) & 0.4427 \\ %
& Q-SAM2$^\dagger$ & W2A4 & 67.10 (-, -) & 0.4750 \\
\cline{2-5}
& \textbf{Ours} & \textbf{W/A 4.80 (Avg.)} & \textbf{74.68 (70.96, 78.40)} & \textbf{0.7557} \\ %

\bottomrule
\multicolumn{5}{l}{$^\dagger$ Quoted from the original paper. MixQSAM2 reports SAM 2 base only, so no SAM 2.1 Small or Tiny entry exists.} \\
\end{tabular}
}
}

\end{table*}
\begin{table}[!t]
\centering
\renewcommand{\arraystretch}{1.00}
\setlength{\tabcolsep}{1.1pt}

\caption{Precision sweep on one Base+ checkpoint using the same SA-V propagation units. Orig. denotes pretrained SAM 2.1. Selection accuracy degrades before oracle candidate quality; metrics follow Section~\ref{subsec:selection_cost}.}
\label{tab:selection_cost}

{\small
\setlength{\tabcolsep}{2.5pt}
\begin{tabular}{l|c|c|c|c|c|c|c}
\toprule
Prec. & $O\uparrow$ & $G\downarrow$ & $S$ & $K$ & Acc$\uparrow$ & $\tau_b$ & Intchr. \\
\midrule
Orig. & 0.8951 & 0.0098 & 0.0302 & 0.674 & 0.597 & $+0.537$ & -\\
\midrule
FP32  & 0.8900 & 0.0073 & 0.0356 & 0.794 & 0.654 & $+0.577$ & 47.2\% \\
8-bit & 0.8864 & 0.0114 & 0.0350 & 0.675 & 0.563 & $+0.519$ & 49.4\% \\
6-bit & 0.8695 & 0.0165 & 0.0353 & 0.532 & 0.485 & $+0.518$ & 39.4\% \\
5-bit & 0.7067 & 0.0376 & 0.0684 & 0.450 & 0.403 & $+0.476$ &  6.5\% \\
4-bit & 0.0593 & 0.0065 & 0.0096 & 0.319 & 0.385 &    -    & 12.1\% \\
\bottomrule
\end{tabular}
}

\medskip

\caption{Selection-regret ablation on Base+ at matched average precision. Each variant is trained separately and evaluated on the same propagation units. $\bar q$, $O$, and $H$ denote mean candidate, oracle, and selected-mask quality; bold marks their highest values.}
\label{tab:sr_probe}

{\small
\setlength{\tabcolsep}{2.1pt}
\begin{tabular}{l|c|c|c|c|c|c|c}
\toprule
Config & Bits & $\bar q\uparrow$ & $O\uparrow$ & $H\uparrow$ & Acc$\uparrow$ & $\mathcal{J}\&\mathcal{F}$ & mIoU \\
\midrule
Prec.-only & 4.791 & 0.5697 & 0.6534 & 0.6260 & 0.558 & 70.47 & 0.7344 \\
Top-tail & 4.792 & 0.5754 & 0.6606 & 0.6323 & 0.558 & 71.34 & 0.7356 \\
Absolute & 4.792 & 0.6014 & 0.6744 & 0.6555 & 0.571 & 70.04 & 0.7365 \\
\textbf{Ours} & 4.791 & \textbf{0.6230} & \textbf{0.6943} & \textbf{0.6723} & 0.563 & 71.09 & 0.7433 \\
\bottomrule
\end{tabular}
}

\end{table}

\begin{figure*}[t]
    \centering
    \includegraphics[width=\linewidth]{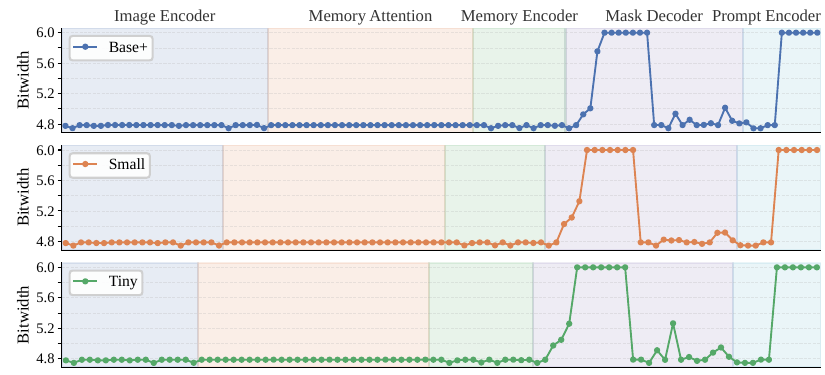}
    \caption{Final per-layer bit allocation map at three model scales.
    Most layers settle into a narrow low-bit region, and among those the controller lowers, the highest lie in the mask decoder, the single highest on the predicted-IoU readout.}
    \label{fig:bit_map}
    \label{fig:bit_profile}
\end{figure*}

Table~\ref{tab:main} compares the learned profile with full precision, uniform PTQ and QAT, and mixed-precision baselines at three model scales.
At under five bits on average, it loses $6.6$, $3.3$, and $1.9$ SA-V points against full precision on Base+, Small, and Tiny, respectively, while staying within $0.014$ COCO mIoU.
It avoids uniform \mbox{W4A4} collapse on Base+ and Tiny.
Base+ exceeds \mbox{W6A6} by $11.1$ points at a lower budget, while uniform quantization already reaches $73.3$ and $74.4$ on Small and Tiny.
At the same average budget, both mixed-precision baselines stay within $0.002$ COCO mIoU of full precision on Base+ but fall to low-single-digit SA-V scores on Base+ and Tiny, while ours remains above $71$ at every scale.
In this comparison, allocations based on single-frame calibration did not preserve video performance.
\rev{With video calibration, a variant beyond their published procedures, both baselines remain at least $14$ points below ours on Base+ (Appendix~\ref{subsec:supp_mpq_adapt}).}
Quoted Q-SAM2 uses a tighter budget and its own protocol, with lower scores at every scale.
MixQSAM2 reports only one scale on a different backbone.

\subsection{Qualitative Evaluation}
\label{subsec:qualitative}

\begin{figure*}[t]
    \centering
    \includegraphics[width=\linewidth]{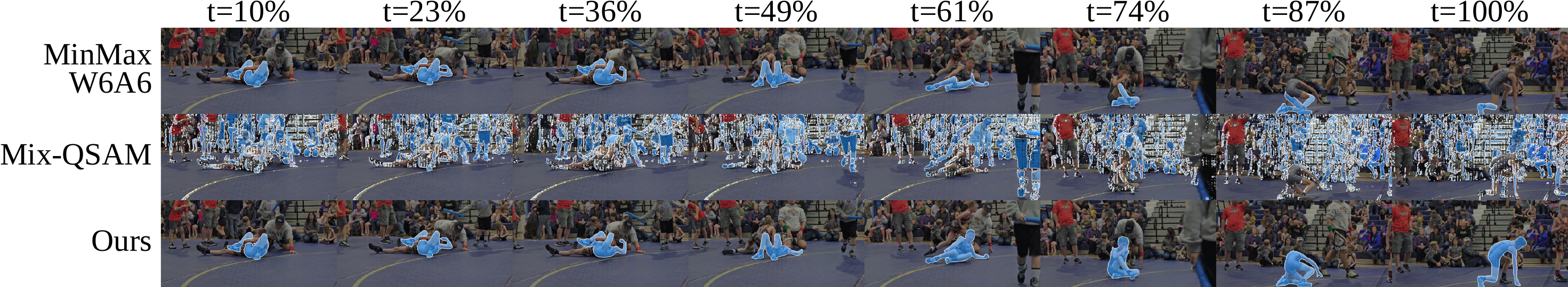}
    \caption{Visualization of video segmentation under quantization (SA-V, Base+). One clip, prompted by the first-frame mask.}
    \label{fig:qual_video}
\end{figure*}

\begin{figure}[t]
    \centering
    \includegraphics[width=\linewidth]{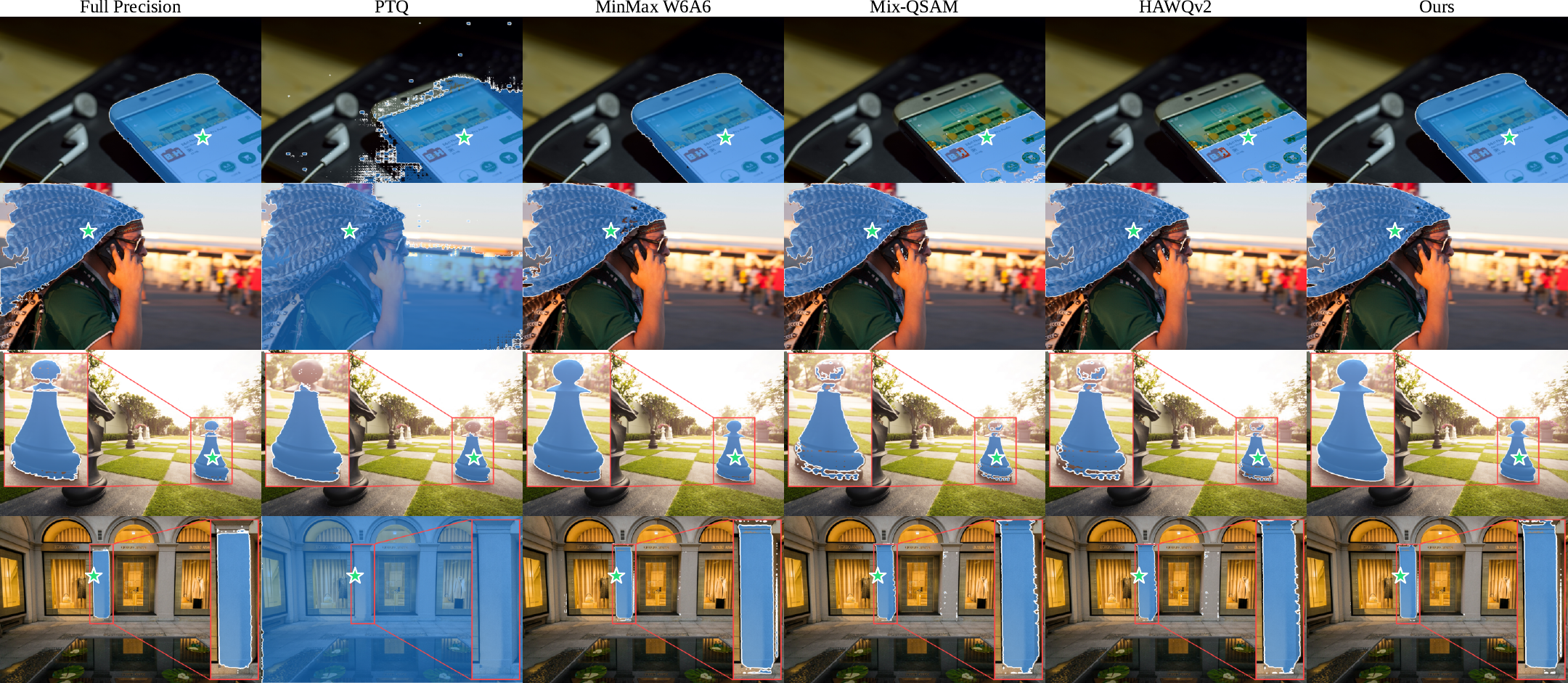}
    \caption{Single-point image segmentation (SA-1B, Base+).
    Masks for one positive point.}
    \label{fig:qual_image}
\end{figure}

MixQSAM masks fragment during video propagation, while the learned profile tracks the target (Figure~\ref{fig:qual_video}).
MixQSAM also leaks and roughens boundaries under static single-point prompts (\mbox{Figure~\ref{fig:qual_image}}), exposing ambiguity removed by boxes.
The uniform MinMax baseline achieves comparable stability only at the higher \mbox{W6A6} budget.

\subsection{Selection Cost across Precisions}
\label{subsec:results}

We execute one trained Base+ checkpoint at uniform $8$, $6$, $5$, and $4$ bits (Table~\ref{tab:selection_cost}).
The $M=3$ candidates give an uninformed selector one-third accuracy.
Eight bits exceeds every learned layer precision and six bits is never lower, so the loss is not caused by stripping away the learned allocation.
At full precision, fine-tuning improved every selection statistic over the original SAM 2.1.
At six bits, oracle quality loses $2.3\%$ but the hit rate drops a quarter ($-16.9$ points, paired bootstrap interval $[-24.8,-9.0]$), while relative selection cost rises $2.3$ times ($[1.43,3.99]$).
At five bits, selection cost rises $6.4$ times ($[3.97,11.96]$), oracle quality loses $21\%$, and the interchangeable share falls from $47.2\%$ to $6.5\%$.

Hard selection accuracy falls significantly at eight, six, and five bits, while the rank correlation declines less, so the selector loses the top of its ordering faster than the ordering itself.
Decomposing the rise in the selection gap through $G=S(1-K)$ splits the four working precisions in two.
Through six bits the opportunity spread does not move, and the whole rise comes from $K$, $+0.0093$ of an observed $+0.0092$.
\looseness=-1 At five bits the candidate set reorganizes, and the rise splits into $+0.0068$ from the widening spread, $+0.0122$ from $K$, and $+0.0113$ from their interaction.

At five bits, within-trajectory normalized spread $\widetilde{\Delta q}$ grows with propagation depth (Figure~\ref{fig:depth}c): $+0.1330$ from the first propagated frame to the third across $58$ trajectories, with interval $[+0.0648,+0.2049]$.
Neither the full-precision control on the same trajectories nor still-image training clips show this rise.
Selection accounts for $53\%$, $31\%$, and $14\%$ of the hard-selected quality drop at eight, six, and five bits, respectively, dominating first before generation takes over.
At four bits, oracle quality collapses to $0.059$, leaving little quality to forfeit and shrinking the gap, so we do not decompose this row.
The interchangeable share rises only through pixel-identical zero-quality candidates with no best candidate.

\subsection{Where Learned Precision Concentrates}
\label{subsec:readout}

The profile learned under $\mathcal{L}_{\mathrm{seg}}$ alone in Figure~\ref{fig:bit_map} is separate from the full-objective \textbf{Ours} rows of Table~\ref{tab:main}.
Among the layers lowered by the controller, the last predicted-IoU layer ranks highest, and the preceding two rank second and fourth.
The segmentation loss supervises both this readout and mask decoding, yet upscaling and hypernetwork layers remain below $4.79$ bits while the final readout layer holds $5.85$.
The sweep and learned allocation identify the same three layers through separate measurements.

\subsection{Effect of the Selection-Regret Objective}
\label{subsec:sr_probe}

We add the selection-regret term at a matched $4.79$-bit budget and report it in Table~\ref{tab:sr_probe}.
Every row trains its own profile and is measured on the units of Table~\ref{tab:selection_cost}, so the two tables share units but not precision.
The term raises the candidate mean by $+0.0533$, the oracle by $+0.0409$, and the obtained quality by $+0.0463$, each with a paired interval excluding zero.
End-task scores are close to the precision-only baseline on SA-V and COCO.
\rev{On held-out SA-V test videos, the term significantly raises hard selection accuracy (Table~\ref{tab:supp_heldout}).}

\begin{table}[t]
\centering
\revtable
\rev{\caption{Held-out selection diagnostic on the SA-V test split (150 videos, 22,091 units). Each column is a paired difference with a 95\% trajectory-clustered bootstrap interval. Restricted applies the regret term to the predicted-IoU head only.}\label{tab:supp_heldout}}
\small
\setlength{\tabcolsep}{3pt}
\renewcommand{\arraystretch}{1.05}
\begin{tabular}{lccc}
\toprule
 & Ours $-$ Prec.-only & Restricted $-$ Prec.-only & Ours $-$ Restricted \\
\midrule
Acc (pp) & $+1.40$ $[+0.05,+2.80]$ & $-0.33$ $[-1.92,+1.15]$ & $+1.74$ $[+0.36,+3.24]$ \\
$K$ & $+0.036$ $[-0.016,+0.097]$ & $+0.001$ $[-0.063,+0.071]$ & $+0.036$ $[-0.014,+0.089]$ \\
$G$ & $-0.0013$ $[-0.0038,+0.0008]$ & $-0.0005$ $[-0.0035,+0.0023]$ & $-0.0008$ $[-0.0032,+0.0016]$ \\
$\bar q$ & $+0.0018$ $[-0.0124,+0.0159]$ & $-0.0035$ $[-0.0186,+0.0115]$ & $+0.0052$ $[-0.0117,+0.0221]$ \\
$O$ & $+0.0021$ $[-0.0128,+0.0169]$ & $-0.0043$ $[-0.0194,+0.0108]$ & $+0.0064$ $[-0.0112,+0.0236]$ \\
\bottomrule
\end{tabular}
\end{table}

Two variants isolate the objective's components.
Averaging only the worst $\lceil \rho N\rceil$ units at tail fraction $\rho$ leaves the single worst unit at the available $N$ and produces under a fifth of the default's movement on all three candidate statistics.
Thus aggregation controls whether the candidate set changes substantially.
Penalizing absolute rather than teacher-relative regret retains most of the movement but finishes lower by $0.0216$, $0.0199$, and $0.0168$, with intervals excluding zero.
The teacher baseline therefore affects the quality obtained.
Ours leads on all three candidate statistics and COCO, while the four rows span only $1.3$ points of $\mathcal{J}\&\mathcal{F}$.
\rev{The Appendix reports sensitivity to regret weight, temperature, margin, tail fraction, and eligibility, three seeds of every variant, the term restricted to the predicted-IoU head, and an 8-bit IoU-head intervention.}

\section{Conclusion}
\label{sec:conclusion}

Selection degrades before the masks do in quantized SAM 2.
Hard selection accuracy falls significantly at eight bits while candidate quality remains within half a percent of full precision.
Candidate quality gives way at five bits, with uneven slot damage and increasing effects across propagation depth.
The segmentation-loss-only profile peaks at the same predicted-IoU readout.
\rev{Teacher-relative selection regret raises candidate-set quality on the training-video units at a matched budget, and on held-out test videos it raises hard selection accuracy.}
At $4.79$ bits, the learned profile retains $71.1$ SA-V $\mathcal{J}\&\mathcal{F}$ while two matched-budget mixed-precision baselines fall below $2.4$.
Why top-choice accuracy degrades faster than overall ranking, and whether this account extends to other models that score their own candidates, remain open as future work.

\subsection*{AI use statement}
We designed the experiments ourselves and did not use AI to implement the core method.
For coding tasks, AI assistance was limited to experiment automation: running sequences of experiments and launching pre-planned follow-up experiments based on the preceding results.
We also used generative AI tools for translation, drafting and revising portions of the manuscript, language polishing, LaTeX formatting, and figure placement.
AI tools provided advice on interpreting results and examining reviewer feedback; we made the final decisions about result interpretation and the manuscript's scientific content.
We reviewed and double-checked AI-assisted code and text, verified and corrected the automation code, and checked text revisions for technical accuracy and preservation of the intended meaning.
We take responsibility for the final content of this work, including AI-assisted text and code.

\subsection*{Ethics statement}
We study quantization for image and video segmentation using the existing SA-1B, SA-V, and COCO2017 datasets.
These datasets include images of people and everyday environments, so use of the data and resulting models should respect privacy and applicable data and model licenses.

\subsection*{Reproducibility statement}
Section~\ref{sec:method} specifies the quantization parameterization, precision-learning procedure, and selection-regret objective.
Sections~\ref{subsec:exp_settings} and~\ref{subsec:implementation} describe the experimental and implementation settings.
The appendix details the datasets, subsets, prompts, and metrics (Section~\ref{subsec:supp_datasets}), hyperparameters and compute environment (Section~\ref{subsec:supp_hparams}), quantization scope and controller settings (Sections~\ref{subsec:supp_scope} and~\ref{subsec:supp_bit-controller-details}), and seed variability (Section~\ref{subsec:supp_seeds}).
Table~\ref{tab:mpq_adaptation_details} documents the baseline adaptations and their calibration limitations.

\section*{Acknowledgement}
This work was supported by the Institute of Information
\& Communications Technology Planning \& Evaluation (IITP)
grant funded by the Korea government (MSIT)
[RS-2021-II211341, Artificial Intelligence Graduate School
Program (Chung-Ang University), and RS-2022-II220124,
Development of Artificial Intelligence Technology for
Self-Improving Competency-Aware Learning Capabilities].
This research was also supported by the AI Seoul Tech Research Support Program of the Seoul Future Foundation.

\bibliography{main}

\clearpage
\appendix
\section*{Appendix}
\suppressfloats[t]

\section{Detailed Experimental Settings}

\subsection{Datasets, Fixed Subsets, Prompts, and Metrics}
\label{subsec:supp_datasets}

Every result in the main paper that we run ourselves follows a closed protocol with fixed training subsets and fixed evaluation prompts.
For quantization-aware fine-tuning, every method we train ourselves starts from the same official pretrained SAM 2 initialization and sees the same fixed SA-1B subset of 1{,}000 training images and the same fixed SA-V subset of 100 training videos.
The comparison therefore isolates precision allocation rather than changes in data, prompts, or evaluation conditions.
Apart from the adaptation paths recorded later, these methods share initialization, fixed subsets, prompt definitions, evaluation splits, and schedule, and the quoted external results are marked as such wherever they appear.

For held-out video evaluation, we use the full SA-V test split of 150 videos.
Evaluation follows the semi-supervised video object segmentation protocol: only the first-frame ground-truth mask is provided as the prompt, no additional prompt is injected after initialization, and we report $\mathcal{J}\&\mathcal{F}$ together with its $\mathcal{J}$ and $\mathcal{F}$ components.
For image evaluation, we use COCO2017 val with ground-truth bounding boxes as prompts and report mean IoU.
The fixed subset specification and evaluation protocol are summarized in Table~\ref{tab:dataset_protocol}.

\begin{table*}[htbp]
\centering
\caption{Dataset, split, prompt, metric, and subset-size summary for the main experimental protocol.}
\label{tab:dataset_protocol}

\small
\setlength{\tabcolsep}{6pt}
\renewcommand{\arraystretch}{1.08}
\begin{tabularx}{\linewidth}{@{}lllXXl@{}}
\toprule
Dataset & Role & Split & Prompt & Metric / use & Subset size \\
\midrule
SA-1B & Train & fixed subset & sampled training masks / objects & quantization-aware fine-tuning only & 1,000 images \\
SA-V & Train & fixed subset & sampled training clips / objects & quantization-aware fine-tuning only & 100 videos \\
SA-V & Eval & test & first-frame GT mask only & $\mathcal{J}\&\mathcal{F}$, with $\mathcal{J}$ and $\mathcal{F}$ also reported & 150 videos \\
COCO2017 & Eval & val2017 & ground-truth box & mIoU & 5,000 images \\
\bottomrule
\end{tabularx}

\end{table*}

\subsection{Hyperparameters and Compute Environment}
\label{subsec:supp_hparams}
\begin{table*}[htbp]
\centering
\caption{Hyperparameters for the learned profile (Base+, Small, Tiny). Entries in
boldface differ from the official SAM 2 configuration~\cite{ravi2024sam2}.}
\label{tab:alpq-sam2-config}

\small
\setlength{\tabcolsep}{4pt}
\renewcommand{\arraystretch}{1.05}
\begin{tabularx}{\linewidth}{@{}lX@{}}
\toprule
Configuration & Value \\
\midrule
Data & \textbf{SA-1B (1{,}000 images), SA-V (100 videos)} \\
Input & resolution 1024, resize to 1024 (square) \\
Precision, epochs & \textbf{FP32 (AMP off)}, \textbf{1 epoch} \\
Batch, clips & batch size 1, \textbf{4 frames per clip}, 3 objects per clip \\
Optimizer & AdamW, \textbf{weight decay 0.05}, grad clip $L_2$ max 0.1 \\
Learning rate & img enc 3e-6, other 5e-6, \textbf{bit ctrl 1e-2}, cosine, no warmup, \textbf{no layer-wise decay} \\
Drop, augment & drop path 0.1 (B+ only), hflip, \textbf{affine (deg 20, shear 15)}, \textbf{color jitter (b 0.1, c 0.05, s 0.05)} \\
Loss, masks & focal 20, dice 1, IoU 1, class 1, correction points 7 \\
Global attn blocks & 5-7-9 (T), 7-10-13 (S), 12-16-20 (B+) \\
Quantization & \textbf{init bits 6, learnable, clamp [2, 8], PACT + EMA + QDrop (0.15)} \\
\bottomrule
\end{tabularx}

\end{table*}

We adopt a unified training and evaluation setup derived from the official SAM 2 configuration~\cite{ravi2024sam2}.
The complete hyperparameter specification is provided in Table~\ref{tab:alpq-sam2-config}, where boldface marks every entry that departs from that configuration.
Everything else, including dataset structure, data augmentation, loss weighting, and the optimization schedule, is inherited unchanged.
We train in FP32 with AMP disabled so that gradients through the learnable precision parameters stay stable, and each run fits on one A6000, which is what makes repeated quantization-aware training affordable at this scale.

\subsection{Exact Quantization Scope and Granularity}
\label{subsec:supp_scope}

\input{Table/supplementary/quant_scope}

\begin{table*}[t]
\centering
\caption{Granularity summary for the main-paper quantization setup.}
\label{tab:granularity_summary}

\small
\setlength{\tabcolsep}{4pt}
\renewcommand{\arraystretch}{1.08}
\begin{tabularx}{\textwidth}{@{}l X@{}}
\toprule
Setting & Value \\
\midrule
Quantized unit & leaf Conv / Linear module \\
Scope accounting &
reported totals count only Conv / Linear leaves, and grouped Q rows in Table~\ref{tab:quant_scope} denote
additional controller-covered entries for scope completeness
\\
Precision controller & one learnable scalar bitwidth per controller entry, applied to every quantized leaf that entry covers \\
Weight / activation coupling & shared precision value for weights and activations of the same leaf module \\
Quantization granularity & per-tensor symmetric fake quantization with a scalar absolute-max scale and zero-point 0 \\
Weight fake-quant insertion & forward pre-hook, with floating-point weights restored immediately after the module forward pass \\
Activation fake-quant insertion & forward hook on module outputs \\
Floating-point exceptions & positional parameters, recurrent-state parameters, task-specific object-pointer /
downsampling paths, and the remaining LayerNorm / LayerNorm2d modules outside
the controller-covered regions \\
Total quantized leaves & 212 / 180 / 164 for Base+ / Small / Tiny \\
\bottomrule
\end{tabularx}

\end{table*}

The totals 212, 180, and 164 refer to quantized Conv / Linear leaves reached from the selected image-encoder, memory-attention, memory-encoder, prompt-encoder, and mask-decoder regions in Base+, Small, and Tiny, respectively.
A single layerwise controller assigns one shared precision value to the weights and activations of each quantized leaf, and we verified the reported totals directly by expanding the configured module roots with the same Conv / Linear leaf-discovery routine used during quantized training.
Controller entries sit at those module roots rather than at individual leaves, so one entry can cover several leaves and applies its value to all of them.
Base+, Small, and Tiny carry $107$, $99$, and $95$ entries.

Under this leaf-based view, the quantized scope covers almost all convolutional and linear operators in the image encoder, memory pathway, and mask decoder, together with the prompt-mask downscaling convolutions.
For compactness, Table~\ref{tab:quant_scope} summarizes the LayerNorm / LayerNorm2d, prompt-embedding, and decoder-token / upsampling entries as grouped Q rows rather than listing every covered component separately, and these grouped rows remain part of the same quantized scope wherever they fall inside the controller-covered memory / prompt / decoder regions, but they do not increase the reported Conv / Linear leaf totals.
The modules kept outside the quantized scope are limited to the FP rows in Table~\ref{tab:quant_scope}: positional parameters, recurrent-state parameters, task-specific object-pointer / downsampling paths, and the remaining LayerNorm / LayerNorm2d modules outside those controller-covered regions.
Table~\ref{tab:granularity_summary} states the granularity and the floating-point exceptions that go with this scope.

Sharing one precision value between the weights and the activations of a leaf keeps the module the unit of allocation, and it is a choice this study makes rather than a restriction the formulation imposes.
The same controller admits a separate value on each side, so decoupled weight and activation precision is available within the identical setup.
We keep the shared setting in the reported results because it makes one number per module the object of comparison across every method in the main table, and because it is the setting under which every baseline is matched.

Running that decoupled setting on the same configuration, objective, and seed
settles at $4.78$ bits on the weights and $4.94$ on the activations, and reads
$70.50$ $(66.86, 74.14)$ $\mathcal{J}\&\mathcal{F}$ and $0.7393$ mIoU against
$71.09$ $(67.35, 74.82)$ and $0.7433$ for the shared setting at $4.79$ bits.
That difference falls inside the seed spread reported later for the shared
setting, so the coupling is a reporting convention rather than a condition for
the result.

Where the two sides separate is itself informative.
The weights stay in one low band everywhere, with regional means spanning
$4.775$ to $4.786$ bits, while the activations rise above them by $0.43$ bits
in the mask decoder and $0.70$ in the prompt encoder, against $0.17$ in the
image encoder and under $0.02$ in the memory pathway.
Freed to move independently, precision therefore lifts in the same two regions
the shared profile lifts, and it lifts on the activation side.

\subsection{Bit Controller and Stabilization Details}
\label{subsec:supp_bit-controller-details}

\begin{table*}[t]
\centering
\caption{Bit-controller, clamp, EMA, and reporting settings used in the default runs.}
\label{tab:controller_settings}

\small
\setlength{\tabcolsep}{4pt}
\renewcommand{\arraystretch}{1.08}
\begin{tabularx}{\textwidth}{@{}l X@{}}
\toprule
Setting & Value \\
\midrule
Initial bitwidth & 6.0 for every quantized leaf module \\
Clamp range & [2.0, 8.0] \\
Controller learning rate & 1e-2 with cosine decay to 1e-3 \\
Bit-gradient normalization & divided by the number of elements in the quantized tensor \\
Bit-gradient clipping & clamped to $\pm 1.0$ per controller parameter \\
Controller smoothing & 0.3 during early training \\
Smoothing end ratio & 0.2 of total training progress, then smoothing relaxes to 1.0 \\
Activation EMA & decay 0.95 \\
PACT & initial clipping parameter 10.0 \\
QDrop & 0.15 \\
Teacher / student RNG & synchronized: the random state is saved before the teacher pass and restored after it \\
Fake-quant insertion & weights quantized before module forward and restored after, activations quantized on module outputs \\
Reported average bits & parameter-weighted mean over quantized leaf modules, and trajectory plots may use a smoothed display curve for readability \\
\bottomrule
\end{tabularx}

\end{table*}

The controller-side mechanisms are stability devices rather than an allocation objective.
We initialize all learnable precisions at $6$ bits, clamp them to $[2, 8]$, and smooth controller updates during the early phase of training so that the precision-only optimization does not react to transient step-level noise.
Activation scaling is further stabilized with EMA and PACT clipping, and activation fake quantization uses QDrop.
\looseness=-1 Because QDrop is stochastic, the random state is captured before the teacher pass and restored after it, so the teacher forward does not perturb the drop masks the student draws.

One prior enters the default runs, and this is the only place it does.
The rate of the controller smoothing is scaled by a static per-layer importance prior.
The prior assigns each layer one of three values, $1$, $10$, or $100$, and was obtained by inspecting gradient magnitudes over a single full-precision epoch on the same training subset, before any quantization was applied.
The controller standardizes these values and converts them into a smoothing multiplier clamped to $[0.6, 1.2]$, which realizes multipliers of $0.92$, $0.98$, and $1.20$ for the three tiers.
Smoothing is active only over the first fifth of training, and the bit-penalty and layerwise distillation terms that would let the prior act on bit values directly are disabled in the default runs.
The prior therefore affects how quickly a layer's precision responds early in training rather than the objective that determines where precision settles.

Implementation-wise, weight fake quantization is inserted immediately before each quantized module forward pass and the original floating-point weights are restored immediately afterward, while activation fake quantization is applied to the module outputs.
Table~\ref{tab:controller_settings} summarizes the exact controller, clamp, smoothing, EMA, and reporting settings used in the main-paper runs.

\subsection{Reporting Conventions}

We keep the reporting convention consistent throughout the main paper and appendix.
COCO2017 val mIoU is reported as a decimal in $[0, 1]$, whereas SA-V metrics $\mathcal{J}$, $\mathcal{F}$, and $\mathcal{J}\&\mathcal{F}$ are reported as percentages.
Average bitwidth is defined as the parameter-weighted arithmetic mean over quantized leaf modules using the shared per-module precision values.
Reported average bits are the final controller values $b_l$, which are also what the deployment translation uses.
The moving average of the precision parameters described in the main paper is a training-time stabilizer, active over the early phase of training and released thereafter, and any smoothing in trajectory figures is display-only.
\looseness=-1 Whenever space permits, we write the video metric as ``$\mathcal{J}\&\mathcal{F}$ ($\mathcal{J}, \mathcal{F}$)'' to make the reporting order explicit.

\section{Precision Profiling Diagnostics}
\label{sec:supp_diagnostics}

\subsection{Representative Bitwidth Trajectories}
\label{subsec:supp_detailed-bit-reduction}

\begin{figure*}[t]
    \centering
    \includegraphics[width=0.98\linewidth]{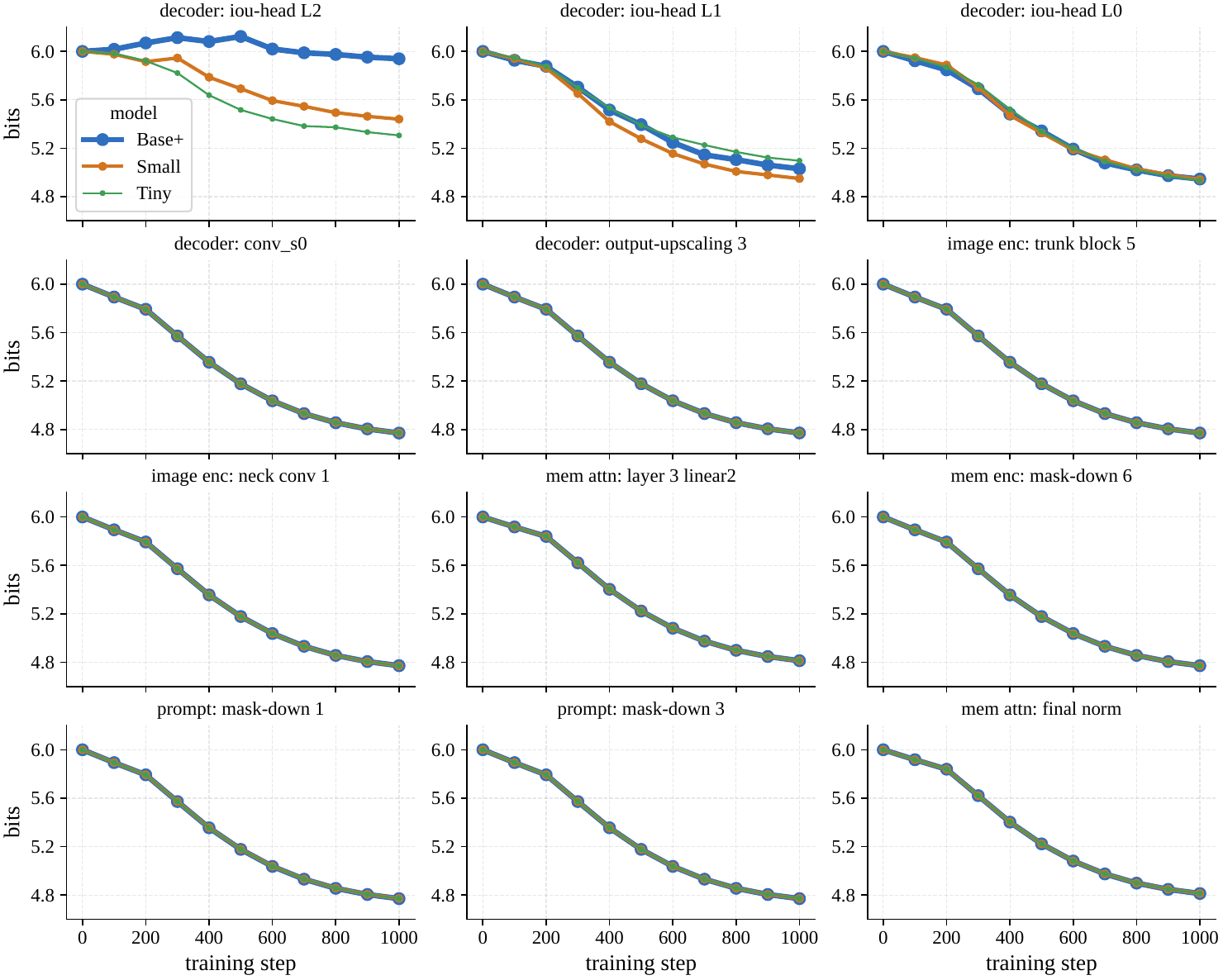}
    \caption{Representative layerwise bitwidth trajectories for Base+, Small, and
    Tiny, on the encoder, memory, decoder, and prompt sides.}
    \label{fig:bitwidth_dynamics}
\end{figure*}

Figure~\ref{fig:bitwidth_dynamics} summarizes the representative layerwise
trajectories under the default precision-only setting.
Across Base+, Small, and Tiny the pattern is the same: every layer starts from a
uniform 6-bit initialization and moves under the same gradient.
Nothing in the objective asks for that movement, since these runs carry no bit
penalty, no budget constraint, and no distillation term.

Where the layers converge is what makes the main paper's two-routes claim
legible.
All $107$ precision parameters of the precision-only Base+ run are optimized
alike, and they converge to two places.
Ninety-four of them settle into a narrow low-bit band.
The other thirteen converge near six bits, because reducing those raises the
loss, and they are the decoder tokens, the four output hypernetwork groups, and
the prompt-side point, no-point, and no-mask embeddings, which together are the
state the decoder builds and scores its candidates from.

Across the ninety-four that settle low, the band is narrow.
The median is $4.7864$ bits and the interquartile range runs from $4.7863$ to
$4.7872$, so half of them occupy a band under a thousandth of a bit wide, and
$78$ of the $94$ lie within $0.05$ bits of the mean.
Eight clear $4.80$ bits and three clear $5.00$, and the highest of them is the
last layer of the predicted-IoU readout.
\looseness=-1 The main paper therefore points at the one readout that stands clear of a band
the rest of the network collapses into, and the same profile that flattens everything else spends its
precision on that readout and on the state the readout scores.

\subsection{Full Per-Layer Allocation Maps}

\begin{figure*}[t]
\centering
\includegraphics[width=0.98\linewidth]{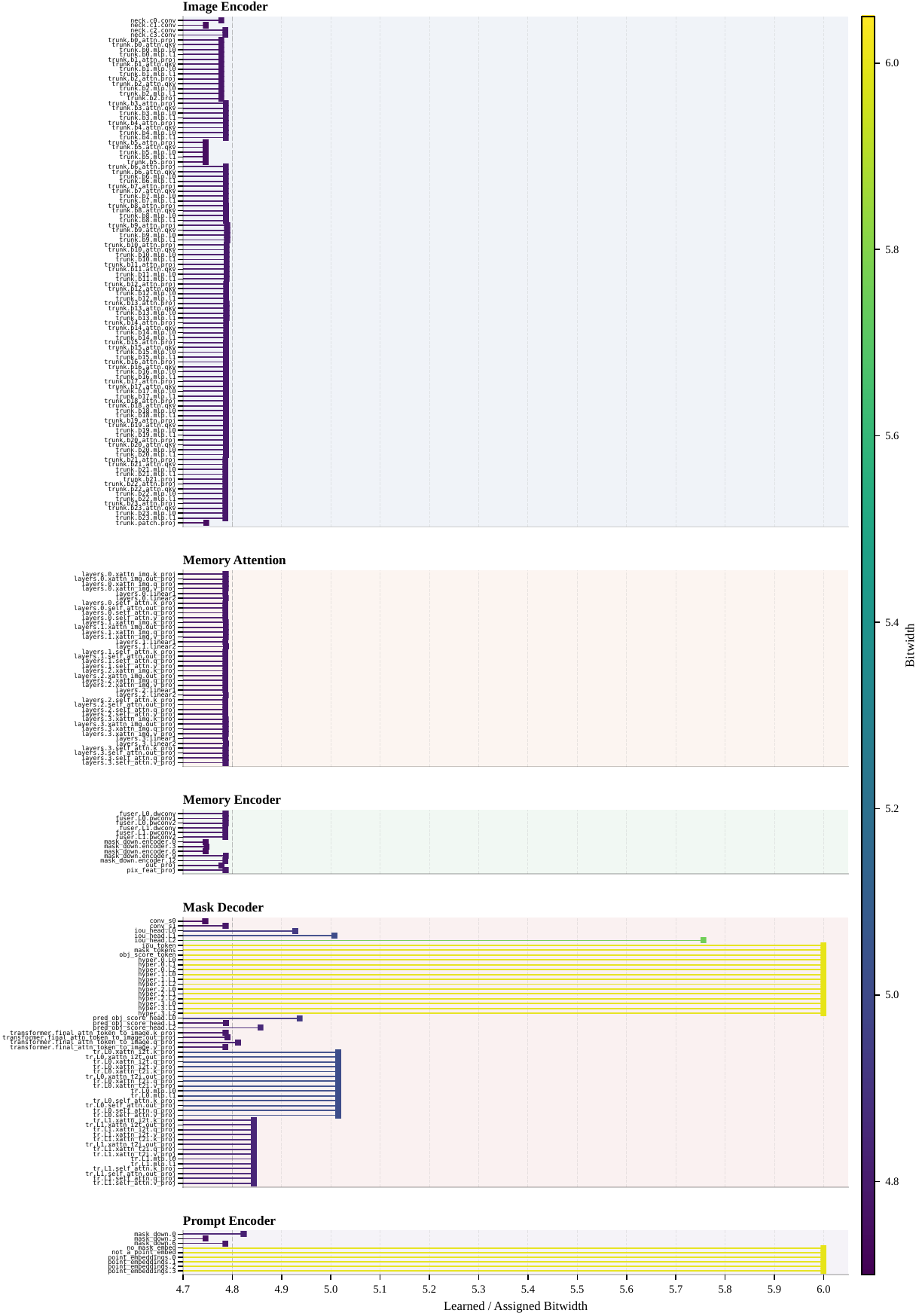}
\caption{Full module map for SAM 2.1 Base+.}
\label{fig:full_map_base_plus}
\end{figure*}

\begin{figure*}[t]
\centering
\includegraphics[width=0.98\linewidth]{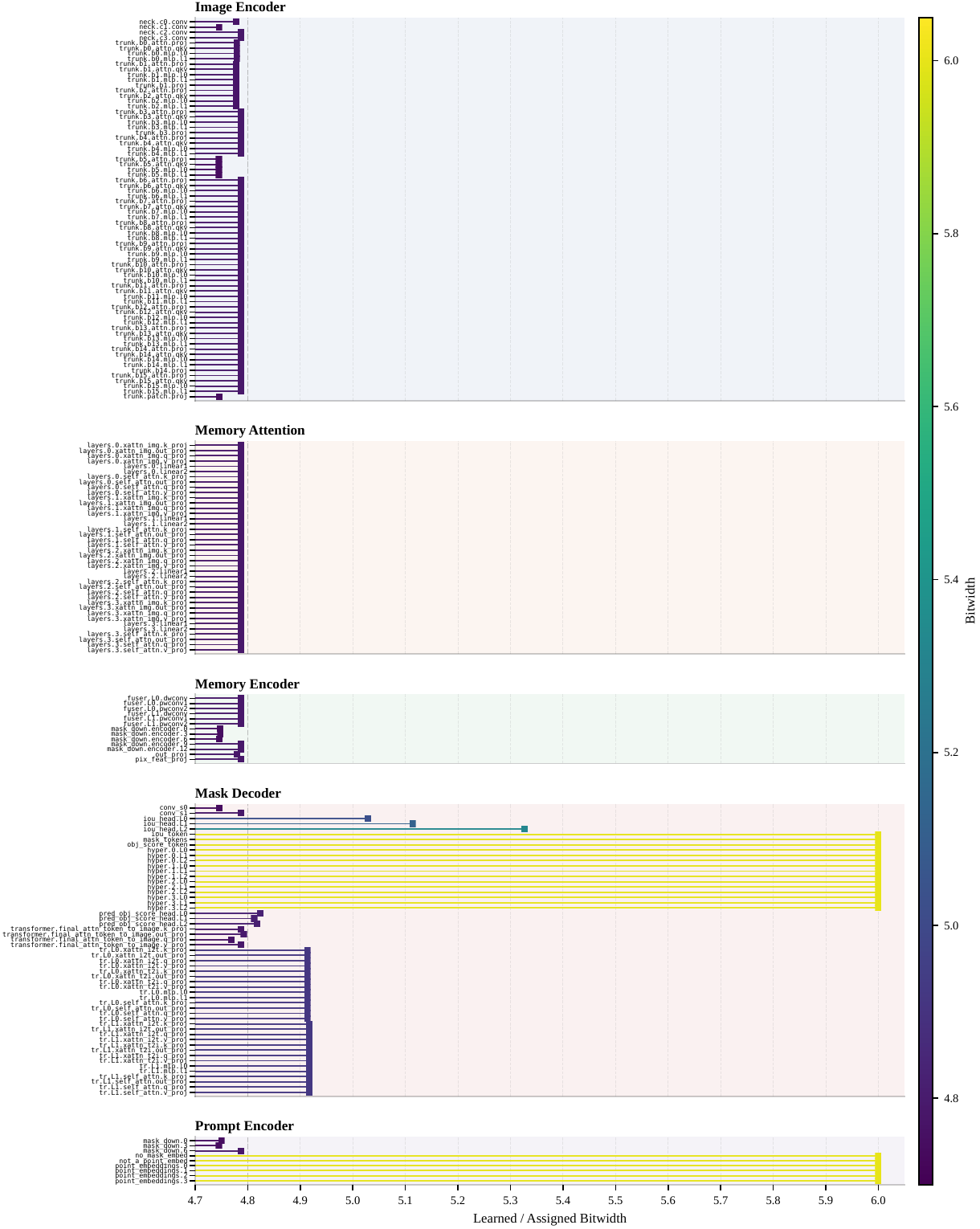}
\caption{Full module map for SAM 2.1 Small.}
\label{fig:full_map_small}
\end{figure*}

\begin{figure*}[t]
\centering
\includegraphics[width=0.98\linewidth]{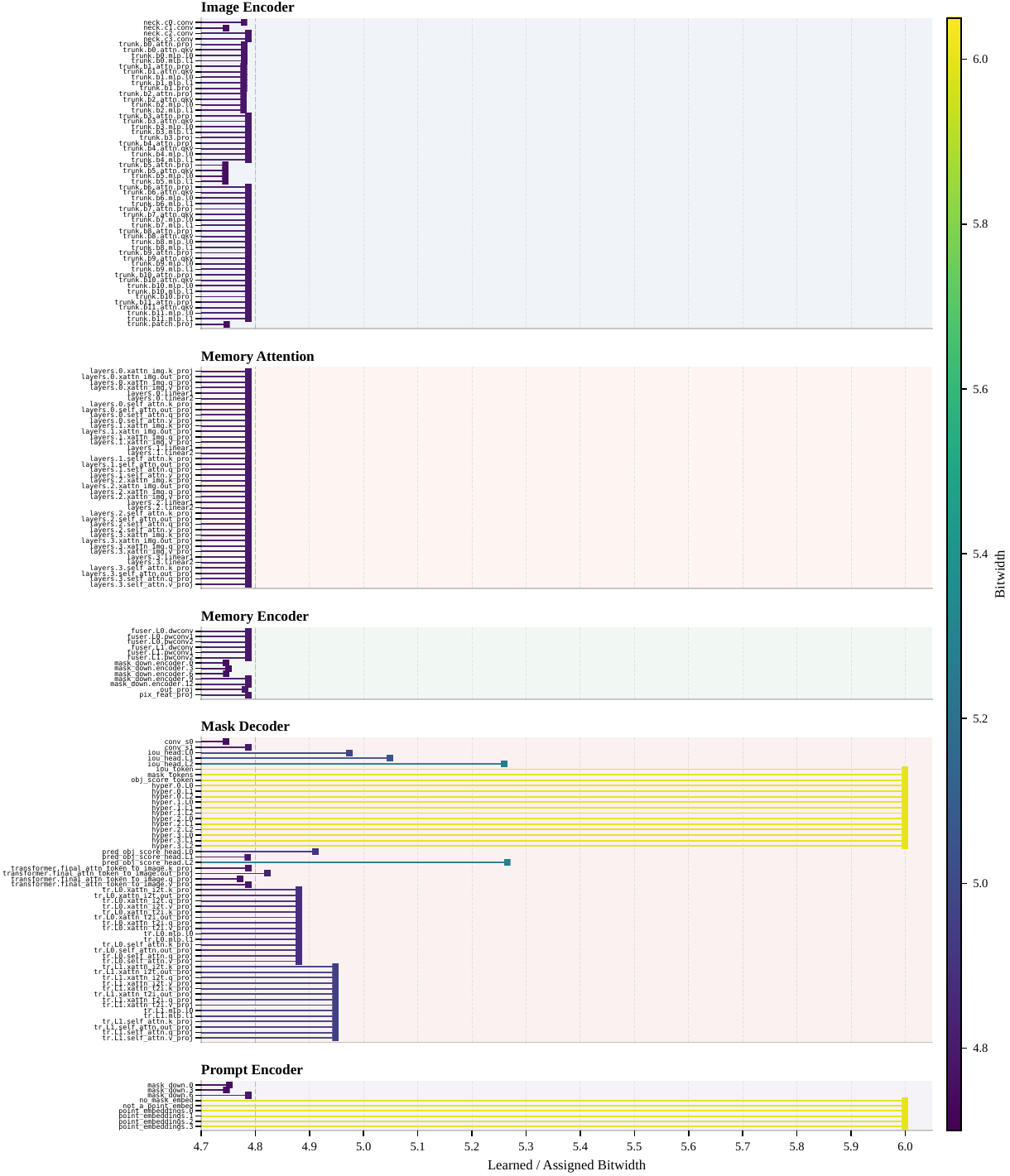}
\caption{Full module map for SAM 2.1 Tiny.}
\label{fig:full_map_tiny}
\end{figure*}

The compact main-paper allocation map is intended as a summary view.
Figures~\ref{fig:full_map_base_plus}, \ref{fig:full_map_small}, and \ref{fig:full_map_tiny} expand the same
final profiles into page-scale visualizations with full module listings for
Base+, Small, and Tiny.
The maps are drawn at leaf granularity, so each map lists $221$, $189$, and
$173$ entries: the Conv / Linear totals of $212$, $180$, and $164$ together with
the nine decoder-token and prompt-embedding entries that do not count toward
those totals.
The thirteen controller entries that converge near six bits appear across them
as twenty-one leaves.
These larger views make the same pattern easier to inspect: a broad low-bit bulk
spans the image encoder and the memory pathway without exception, while every
leaf above that bulk falls in the mask decoder or the prompt encoder.

\subsection{Module-Family Precision Statistics}

Grouping the same profile by module family sharpens where the precision goes.
On Base+ the image encoder, the memory attention, and the memory encoder sit at
familywise means of $4.783$, $4.786$, and $4.777$ bits, and not one of their
leaves rises above $4.79$.
\looseness=-1 The mask decoder and the prompt encoder hold everything that does, at familywise
means of $5.218$ and $5.595$ and medians of $5.015$ and $6.000$.

The split holds at every scale and at the same size.
The decoder carries $55$ leaves of which $15$ converge near six bits, and the
prompt encoder carries $9$ of which $6$ do, on Base+, Small, and Tiny alike,
while the three feature-extraction families carry none.
The two families that hold the elevated precision are the ones that carry the
prompt state and the candidate readout.
The readout is what the main paper's two independent routes single out, and the
prompt state is what it scores.

\section{Discretization and Hardware Translation}

\subsection{Evaluation-Time Discretization Clarification}
\label{subsec:supp_eval_discrete}

This clarification is important for interpreting the main-paper numbers. As stated in the main paper, our method optimizes a continuous layerwise precision parameter $b_l$, but the actual weights and activations are always processed through fake quantization with rounding to the integer grid. Accordingly, the reported main-paper results are not obtained from a hypothetical fractional-bit arithmetic path: they already correspond to integer-grid fake-quant inference under the learned layerwise profile. The role of the continuous controller is only to make the precision profile trainable by gradient descent.

More concretely, during training the controller parameters remain continuous so that the layerwise precision profile can be updated by backpropagation, but every fake-quantized tensor is still rounded to the integer grid during forward computation. The same is true at evaluation time: the learned layerwise profile is applied through fake quantization with integer-grid rounding, and no fractional-bit arithmetic is used to produce the reported COCO or SA-V numbers.

The continuous controller parameter should therefore not be conflated with continuous-valued runtime arithmetic. It selects a grid, and the arithmetic on that grid is integer throughout.

\subsection{Backend Support Matrix and Runtime Caveats}

This study addresses hardware translation on two fronts. It evaluates every reported number through integer-grid fake quantization under the learned layerwise profile, and it measures the image encoder and image-path decoder subgraphs on TensorRT against FP32, FP16, and INT8 reference engines. The image path is what the present conversion flow covers, and video segmentation accuracy is reported in the main results.

The evaluation setting throughout is shared weight and activation precision at a single value per module, which is the setting the learned controller produces and the one the comparison in the main paper holds fixed across methods. Weight-only INT4 kernels operate outside that setting and would change what the comparison isolates.

\subsection{Image-Path TensorRT Proxy Details}
\begin{table*}[t]
\centering
\caption{Estimated TensorRT latency (ms) on the image path. Each entry is reported in the order Base+ / Small / Tiny.}
\label{tab:latency}

\small
\renewcommand{\arraystretch}{0.95}
\setlength{\tabcolsep}{3.0pt}
\begin{tabular}{l r c c c}
\toprule
Method & Avg. bits &
Enc. p50 (B+/S/T) $\downarrow$ &
Dec. p50 (B+/S/T) $\downarrow$ &
Total p50 (B+/S/T) $\downarrow$ \\
\midrule
FP32            & 32.00 & 43.53 / 31.17 / 28.61 & 3.19 / 2.05 / 1.63 & 46.77 / 33.28 / 30.23 \\
PTQ             & 4.00  & 26.74 / 17.00 / 15.32 & 3.47 / 2.12 / 1.76 & 30.27 / 19.25 / 17.09 \\
MinMax          & 6.00  & 29.13 / 18.44 / 16.87 & 3.05 / 2.06 / 1.50 & 32.25 / 20.59 / 18.36 \\
HAWQv2          & 4.80  & 28.96 / 18.13 / 16.58 & 2.34 / 1.65 / 0.98 & 31.30 / 19.79 / 17.56 \\
MixQSAM        & 4.80  & 29.28 / 18.37 / 16.89 & 2.33 / 1.62 / 0.96 & 31.61 / 20.04 / 17.85 \\
\textbf{Ours} & 4.79 & \textbf{28.24} / \textbf{17.58} / \textbf{16.02} & \textbf{2.00} / \textbf{1.45} / \textbf{0.83} & \textbf{30.26} / \textbf{19.03} / \textbf{16.86} \\
\bottomrule
\end{tabular}

\end{table*}

Table~\ref{tab:latency} reports an image-path proxy. We benchmark the image encoder and the image-path mask decoder subgraphs on a single NVIDIA RTX A6000 at batch size 1 and resolution $1024 \times 1024$, using TensorRT \path{trtexec}. We profile each engine with 30 warm-up iterations and 200 measured iterations. The full-precision row of Table~\ref{tab:latency} is the FP32 reference engine, and the mixed operating points are estimated from the FP16 and INT8 engines by translating selected lower-precision layers to the INT8 kernel while the remaining layers keep the FP16 kernel.

Encoder and decoder latencies are reported separately and then aggregated as image-path $p50$ estimates. The memory encoder, memory attention, recurrent state updates, and the full video propagation loop are excluded from this proxy study, so the reported numbers are hardware-translation evidence on the image path rather than end-to-end video throughput.

\begingroup\revtable
\subsection{Integer Storage and Supported Precision Sets}
\label{subsec:supp_integer}

\begin{table}[t]
\centering
\revtable
\rev{\caption{Integer conversion of the learned Base+ profile. Each snapped row receives one fixed-bit QAT epoch. MinMax rows are from Table~\ref{tab:main}, and one more QAT epoch did not improve them.}\label{tab:supp_integer}}
\small
\setlength{\tabcolsep}{4pt}
\renewcommand{\arraystretch}{1.05}
\begin{tabular}{llccc}
\toprule
Profile & Set & Bits & $\mathcal{J}\&\mathcal{F}\uparrow$ & mIoU$\uparrow$ \\
\midrule
Ours & learned & 4.79 & 71.09 & 0.7433 \\
\midrule
Ours-derived, nearest & $\{5,6\}$ & 5.01 & \textbf{67.01} & \textbf{0.7281} \\
MinMax W5A5 & $\{5\}$ & 5.00 & 55.06 & 0.7262 \\
\midrule
Ours-derived, budget-matched & $\{4,8\}$ & 4.79 & \textbf{53.68} & \textbf{0.7211} \\
Random-matched & $\{4,8\}$ & 4.79 & 43.01 & 0.6684 \\
MinMax W4A4 & $\{4\}$ & 4.00 & 41.97 & 0.5787 \\
\bottomrule
\end{tabular}
\end{table}

\rev{The continuous $b_l$ sets the step size of each layer's integer grid (Appendix~\ref{subsec:supp_eval_discrete}).
A layer below five bits uses fewer integer levels than a 5-bit grid, so its codes fit in a 5-bit container without changing any value, and the entries near six bits fit in 6-bit containers.
Stored this way, the learned Base+ profile takes $50.45$ MB in $93$ five-bit and $14$ six-bit containers, $5.007$ bits on average, against $322.4$ MB at FP32.
All reported accuracies already use these integer codes.

Current integer backends provide 4- and 8-bit kernels but not 5- or 6-bit ones, so Table~\ref{tab:supp_integer} also maps the profile onto $\{5,6\}$ and onto $\{4,8\}$.
The budget-matched $\{4,8\}$ assignment raises the layers the learned profile ranks highest to $8$ bits and keeps the average at $4.79$ bits, with $51$ of $107$ layers at $8$ bits.
The random-matched control uses the same budget and starting checkpoint and only randomizes which layers receive $8$ bits.
Every snapped row receives one fixed-bit QAT epoch on the same data, loss, and evaluation protocol.
The uniform baselines are trained at their integer widths from the start, so they have no snapping step to adapt to.}
\endgroup

\section{Causal Validation and Training Diagnostics}

\subsection{Intervention Group Definitions}
\begin{table}[t]
\centering
\caption{Causal intervention on precision-critical layers, all rows Base+. The uniform W4 PTQ row of block (A) is an independent PTQ run and is not the PTQ entry of the main comparison table.}
\label{tab:intervention}

\small
\setlength{\tabcolsep}{4pt}
\renewcommand{\arraystretch}{1.05}
\begin{tabular}{lcc}
\toprule
Intervention setting & Avg bits & $\mathcal{J}\&\mathcal{F}\uparrow$ $(\mathcal{J}, \mathcal{F})$ \\
\midrule
\multicolumn{3}{l}{\textbf{(A) Collapse Elimination (from uniform W4 PTQ baseline)}} \\
\midrule
Baseline W4 PTQ & 4.00 & 48.0 (46.3, 49.7) \\
\quad $+$ 8-bit Memory Attention & 4.69 & 48.5 (46.6, 50.5) \\
\quad $+$ 8-bit Output Heads & 4.23 & 49.6 (47.8, 51.4) \\
\rev{\quad $+$ 8-bit IoU Head only} & \rev{4.04} & \rev{49.2 (47.4, 51.0)} \\
\quad $+$ 8-bit Both Critical Sets & 4.93 & \textbf{50.8 (48.9, 52.8)} \\
\midrule
\multicolumn{3}{l}{\textbf{(B) Collapse Reproduction (from the precision-only profile)}} \\
\midrule
Baseline precision-only profile & 4.79 & \textbf{70.5 (66.7, 74.2)} \\
\quad $\rightarrow$ Force Tokens to 4-bit & 4.75 & 66.7 (63.0, 70.3) \\
\quad $\rightarrow$ Force Hypernetworks to 4-bit & 4.77 & 66.4 (62.7, 70.0) \\
\quad $\rightarrow$ Force Entire Decoder to 4-bit & 4.60 & 66.2 (62.3, 70.1) \\
\bottomrule
\end{tabular}

\end{table}

\looseness=-1 The post-hoc intervention groups in Table~\ref{tab:intervention} follow the broader
\emph{controller-covered functional regions} set out in the quantization scope above, and each is a causal
stress test or restoration on them.

The \textbf{Memory Attention} group covers \path{memory_attention.*} (53 affected module weights, 7.33\% of the Base+ parameters) and lies fully inside the default quantized leaf scope. The \textbf{Output Heads} group covers
\path{sam_mask_decoder.output_hypernetworks_mlps.*},
\path{sam_mask_decoder.output_upscaling.*}, and
\path{sam_mask_decoder.iou_prediction_head.*}
(18 affected module weights, 0.95\%).
Under that scope, the hypernetwork and score-head MLPs contribute counted
Conv / Linear leaves, whereas the output-upscaling path is shown as a grouped Q
entry for the same controller-covered decoder readout region. We include the full
functional readout path here because the intervention is defined over causal decoder
behavior rather than over the counted leaf list alone. The \textbf{Both Critical Sets} restoration used in the collapse-elimination block is the union of these two groups (71 affected module weights, 8.27\%).
\rev{The \textbf{IoU Head} group is its subset \path{sam_mask_decoder.iou_prediction_head.*} (3 affected module weights, 0.16\%).}

The remaining stress-test groups are smaller and more specialized. The \textbf{Tokens} group covers
\path{sam_mask_decoder.{iou_token,mask_tokens,obj_score_token}} and
\path{sam_prompt_encoder.{point_embeddings,not_a_point_embed,no_mask_embed}}
(9 affected parameters, $<0.01\%$).
These token and prompt-state entries do not contribute to the reported Conv / Linear
leaf totals, but they are recorded in Table~\ref{tab:quant_scope} as grouped Q entries inside the same
controller-covered decoder / prompt regions and are therefore included in the
functional-group intervention analysis. \textbf{Hypernetworks} is the subset \path{sam_mask_decoder.output_hypernetworks_mlps.*} (12 affected module weights, 0.69\%) and lies inside the default quantized scope. \textbf{Entire Decoder} spans \path{sam_mask_decoder.*} (67 affected module weights,
5.21\%) and therefore combines counted Conv / Linear leaves with grouped Q
entries from the decoder-token and output-upscaling parts of the same controller-covered
decoder region. In the collapse-elimination block, the selected groups are restored from uniform W4 PTQ to W8 in a post-hoc weight-only intervention, whereas in the collapse-reproduction block the corresponding groups are stress-tested by forcing them to W4 starting from the precision-only baseline.

\subsection{Expanded Commentary on the Intervention Results}

All intervention results in Table~\ref{tab:intervention} should be read in the
semi-supervised SA-V setting, where first-frame initialization errors can be
propagated over time.
This temporal structure explains the asymmetry between the two restoration
groups in the collapse-elimination block.
Although Memory Attention covers a much larger parameter share than Output
Heads, restoring only Memory Attention
still leaves the final post-hoc mask-generation path quantized.
By contrast, the Output-Head group sits directly on the readout path that
converts decoder tokens into mask coefficients, upsampled masks, and quality
scores on every frame, so restoring it produces a larger immediate recovery.

The collapse-reproduction block tells the complementary story, and it lands on
the same entries the profile does.
The Hypernetworks group is the four output hypernetwork controller entries and
the Tokens group is the three decoder tokens together with the six prompt-side
embeddings, which are exactly the thirteen entries that converge near six bits
in the precision-only profile.
Forcing them to 4-bit therefore reverses the only place where the objective
resists the descent.

Both groups hold under $1\%$ of the Base+ parameters.
The global average bitwidth stays next to the baseline under either
intervention, at $4.77$ and $4.75$ against $4.79$.
Both nonetheless cost about four points of $\mathcal{J}\&\mathcal{F}$.
The Entire-Decoder intervention hurts barely more than either, so the
decoder-wide failure is already concentrated in this compact set rather than
spread across the family.

Read together with that profile, the two directions agree without sharing a
measurement.
The objective declines to lower these thirteen entries when it is free to place
precision, and forcing them down costs far more than their parameter share
predicts.
Precision-critical behavior in SAM 2 is therefore sparse and functionally
structured rather than proportional to raw parameter count.

\subsection{Why Simple Precision Policies Do Not Suffice}
\label{subsec:supp_simple_policies}

\begin{table}[t]
\centering
\caption{Fixed precision policies against the learned profile on Base+. All rows
use the same data, loss, and evaluation protocol.}
\label{tab:simple_policies}

\small
\setlength{\tabcolsep}{4pt}
\renewcommand{\arraystretch}{1.05}
\begin{tabular}{lccc}
\toprule
Precision policy & Avg bits & $\mathcal{J}\&\mathcal{F}\uparrow$ & mIoU$\uparrow$ \\
\midrule
Learned profile (ours) & 4.79 & \textbf{71.09} & \textbf{0.7433} \\
\midrule
Decoder-high heuristic & 5.04 & 35.39 & 0.6301 \\
Uniform W5A5 QAT & 5.00 & 55.06 & 0.7262 \\
\bottomrule
\end{tabular}

\end{table}

If the decoder is where precision matters, the obvious move is to raise the
whole decoder and be done.
Table~\ref{tab:simple_policies} runs that policy.
Assigning 8 bits to the entire mask decoder and 4 bits elsewhere spends
\emph{more} average precision than the learned profile, at $5.04$ bits against
$4.79$, and loses $35.7$ points of $\mathcal{J}\&\mathcal{F}$.
Raising a whole functional region is not what the profile does, and doing it
costs more and delivers far less.

A uniform policy at a comparable budget does better than the heuristic and still
falls $16.0$ points short.
Uniform W5A5 quantization-aware training reaches $55.06$ at $5.00$ bits, so
neither spending the budget evenly nor spending it on one region reproduces
what the learned allocation buys.

Both controls spend more average precision than the learned profile and both
fall well short of it, so the result does not follow from the size of the
budget.

One further control rules out the training schedule.
Applying the same adaptation schedule to the full-precision model gives
$77.16$ $\mathcal{J}\&\mathcal{F}$ against the $77.67$ of the untouched
full-precision baseline, so the extra optimization does not by itself produce a
gain, and what the profile contributes is where precision is placed under
quantization.

\subsection{Objective Sensitivity}
\label{subsec:supp_sensitivity}

\begin{table*}[t]
\centering
\caption{One-factor sensitivity of the regret objective, read on candidate-level
statistics. Coll. is the fraction of units whose candidates are interchangeable,
and $E_{10}$ is the mean of the largest tenth of the per-unit excess regret.
Boldface marks the best value in a column.}
\label{tab:sr_sensitivity}

\small
\setlength{\tabcolsep}{5pt}
\renewcommand{\arraystretch}{1.05}
\begin{tabularx}{\linewidth}{@{}Xccccccccc@{}}
\toprule
Condition & $\bar q\uparrow$ & $O\uparrow$ & $H\uparrow$ & $S\downarrow$ & $G\downarrow$ & $K\uparrow$ & Acc$\uparrow$ & Coll.$\downarrow$ & $E_{10}\downarrow$ \\
\midrule
Default ($\rho=1$, $\lambda_{\mathrm{sr}}=1.641$, $\tau=0.2$\rev{, $\gamma=0$}) & 0.6230 & 0.6943 & 0.6723 & 0.0713 & \textbf{0.0219} & 0.6923 & 56.3\% & \textbf{2.2\%} & \textbf{0.1075} \\
\midrule
$\rho=0.25$ & 0.5782 & 0.6660 & 0.6423 & 0.0878 & 0.0237 & \textbf{0.7296} & \textbf{61.9\%} & 6.9\% & 0.1581 \\
$\rho=0.50$ & \textbf{0.6282} & \textbf{0.6984} & \textbf{0.6759} & 0.0702 & 0.0226 & 0.6785 & 60.2\% & 5.6\% & 0.1076 \\
$\lambda_{\mathrm{sr}}\times 0.5$ & 0.6176 & 0.6870 & 0.6596 & 0.0694 & 0.0274 & 0.6053 & 50.2\% & 3.0\% & 0.1256 \\
$\lambda_{\mathrm{sr}}\times 2$ & 0.5915 & 0.6715 & 0.6464 & 0.0800 & 0.0251 & 0.6857 & 52.4\% & 7.4\% & 0.1441 \\
$\tau\times 0.5$ & 0.5918 & 0.6700 & 0.6466 & 0.0782 & 0.0234 & 0.7008 & 55.4\% & 6.9\% & 0.1372 \\
$\tau\times 2$ & 0.5768 & 0.6607 & 0.6178 & 0.0840 & 0.0430 & 0.4884 & 51.1\% & 3.9\% & 0.1878 \\
\leavevmode\rev{$\gamma=0.005$} & \rev{0.6057} & \rev{0.6746} & \rev{0.6505} & \rev{\textbf{0.0689}} & \rev{0.0241} & \rev{0.6503} & \rev{54.1\%} & \rev{3.5\%} & \rev{0.1246} \\
\leavevmode\rev{$\gamma=0.01$} & \rev{0.5903} & \rev{0.6632} & \rev{0.6335} & \rev{0.0729} & \rev{0.0297} & \rev{0.5930} & \rev{58.4\%} & \rev{6.1\%} & \rev{0.1411} \\
\bottomrule
\end{tabularx}

\end{table*}

The objective carries settings we chose rather than derived, and
Table~\ref{tab:sr_sensitivity} moves each one alone.
Each row is a separate Base+ run trained from the same initialization, seed,
schedule, and data order, so the rows differ only in the setting named.
All rows are then measured on one fixed manifest of 231 SA-V propagation units,
which makes the columns comparable across rows.
The tail readout $E_{10}$ is the mean of the largest tenth of the per-unit
excess regret, applied identically to every row rather than being the training
objective of any one of them.

Halving or doubling the regret weight loses in both directions on every
quantity the term is written to reduce.
Both raise the hard gap $G$, the collapsed fraction, and the tail readout
$E_{10}$, and halving the weight also drops the normalized skill $K$ from
$0.6923$ to $0.6053$, the largest fall of any row except the widened
temperature \rev{and the larger margin}.
Widening the temperature to $\tau=0.4$ costs the most of any row on six of the
nine columns, nearly doubling $G$ to $0.0430$ and cutting $K$ to $0.4884$,
which is consistent with a softened selection distribution that no longer
separates the candidates the objective is meant to rank.
Narrowing it to $\tau=0.1$ is milder but still loses on $G$ and on $E_{10}$.
\rev{A positive margin $\gamma$ in Eq.~\eqref{eq:sr_obj} leaves regret below the margin unpenalized.
\looseness=-1 Both margins we tried raise the hard gap, the collapsed fraction, and the tail readout, and the larger one also lowers candidate quality.}

The tail fraction behaves differently.
Restricting the mean to the worst quarter of the units raises $K$ to $0.7296$
and hard selection accuracy to $61.9\%$, yet it
pays for them with the widest spread $S$ and a threefold rise in collapsed
units.
Restricting it to the worst half is better than the default on candidate
quality, on the oracle and selected levels, and on spread.
What the default holds is the three quantities the term is written to reduce.
It has the lowest hard gap, at $0.0219$ against $0.0226$ for the nearest row,
and the lowest collapsed fraction, at $2.2\%$ against $3.0\%$.
On the tail readout $\rho=0.5$ ties it, at $0.1076$ against $0.1075$, and the
next row after those two stands at \rev{$0.1246$}.
No other setting holds all three.

Each condition is one training seed, so the differences carry no interval\rev{.}
\rev{Retrained for end-task evaluation, the default gives the highest SA-V and COCO scores among the weight, temperature, and margin settings.}

\subsection{Upweighting the Native Predicted-IoU Loss}
\label{subsec:supp_native_iou}

SAM 2 already trains a predicted-IoU head, so a reader may reasonably ask what
the regret term adds over simply weighting that head more heavily.
\looseness=-1 We doubled the native IoU loss weight, held the seed and every other setting
fixed, and landed at $4.791$ bits, the same operating point as the regret run.

On the candidate level the two objectives separate.
Over one manifest of $1{,}005$ units on $405$ trajectories, larger than the
$231$-unit set used above and applied identically to both runs, selected
candidate quality falls by $0.0169$ under the native loss, with a
trajectory-clustered bootstrap interval of $[-0.0240,-0.0099]$, while excess
regret, the hard gap, hard selection accuracy, and the collapsed fraction all
move by amounts whose intervals cross zero.
Weighting the head more heavily therefore does not improve the comparison the
head is used for.

The end-task reading goes the other way.
The native-loss run reaches $72.89$ $(69.18, 76.61)$ against $71.09$ $(67.35,
74.82)$ on SA-V and $0.7402$ against $0.7433$ on COCO, and we report this as
measured.
It sits with what the main paper reports for this term, which raises
candidate-set quality at a matched budget while end-task scores stay close to
the precision-only baseline.
The run it is compared against carries a seed spread of $1.82$ points, reported
below.

\subsection{Eligibility of the Measured Units}
\label{subsec:supp_eligibility}

\begin{table*}[t]
\centering
\caption{Sensitivity of the reported candidate statistics to the eligibility
rule. Arrows are omitted because the rows describe different populations
rather than competing methods.}
\label{tab:eligibility_sensitivity}

\small
\setlength{\tabcolsep}{6pt}
\renewcommand{\arraystretch}{1.05}
\begin{tabularx}{\linewidth}{@{}Xcccccccc@{}}
\toprule
Measured population & Units & $\bar q$ & $O$ & $H$ & $S$ & $G$ & $K$ & Acc \\
\midrule
Mask-conditioned only (default rule) & 231 & 0.6230 & 0.6943 & 0.6723 & 0.0713 & 0.0219 & 0.6923 & 56.3\% \\
Point history admitted (relaxed rule) & 428 & 0.5444 & 0.6097 & 0.5842 & 0.0653 & 0.0255 & 0.6090 & 49.1\% \\
\midrule
Units the relaxed rule adds & 197 & 0.4436 & 0.5034 & 0.4762 & 0.0599 & 0.0273 & 0.5441 & 46.2\% \\
\bottomrule
\end{tabularx}

\end{table*}

The reported candidate statistics are measured on propagation frames whose
conditioning comes from memory alone, and Table~\ref{tab:eligibility_sensitivity}
asks what changes when that filter is relaxed.
This is a measurement rule applied forward on the fixed checkpoint of the main
paper, not a training objective we removed, and the two rows are read from the
same 287 batches.

The relaxed rule admits trajectories whose conditioning history contains a
point prompt, while still measuring only later unprompted propagation frames,
and it does not re-measure the same units.
It recruits 197 further units whose candidates are worse to begin with, at
$\bar q$ $0.4436$ against $0.6230$ on the default set, so the two population
rows are not a paired before-and-after on one set of units, as the third row
shows.
Admitting them lowers the candidate levels and the selector figures alike, with
$\bar q$ falling from $0.6230$ to $0.5444$ and hard selection accuracy from
$56.3\%$ to $49.1\%$, while the hard gap $G$ rises from $0.0219$ to $0.0255$.
What the comparison establishes is that the absolute level of these statistics
depends on which conditioning regime is measured.
It does not establish that the objective transfers to point-conditioned
trajectories, and we do not read it that way.

\subsection{Robustness of the Operating Point}
\label{subsec:supp_seeds}

\begin{table*}[t]
\centering
\caption{Robustness diagnostics on Base+. Metrics are SA-V
$\mathcal{J}\&\mathcal{F}$ / COCO mIoU.}
\label{tab:robust_comp}

\small
\setlength{\tabcolsep}{5.5pt}
\renewcommand{\arraystretch}{1.05}
\begin{tabular}{l r r | l r r | l r r}
\toprule
\multicolumn{3}{c|}{\textbf{Seed}} &
\multicolumn{3}{c|}{\textbf{Bit-controller LR}} &
\multicolumn{3}{c}{\textbf{Init bits}} \\
\cmidrule(lr){1-3}\cmidrule(lr){4-6}\cmidrule(lr){7-9}
Setting & Bits & Metric &
Setting & Bits & Metric &
Setting & Bits & Metric \\
\midrule
123 & 4.7911 & 71.09/0.7433 &
$1\times$ & 4.7911 & 71.09/0.7433 &
6 & 4.7911 & 71.09/0.7433 \\
124 & 4.7917 & 69.27/0.7396 &
$0.5\times$ & 5.3760 & 77.05/0.7557 &
8 & 6.4155 & 75.67/0.7597 \\
125 & 4.7909 & 69.96/0.7347 &
$2\times$ & \multicolumn{2}{r|}{diverged} &
\multicolumn{3}{c}{ } \\
\bottomrule
\end{tabular}

\end{table*}

\looseness=-1 The main paper reports one checkpoint per scale, and
Table~\ref{tab:robust_comp} gives what moves around it on Base+.

The learned budget is tightly concentrated across seeds, at
$4.7911$, $4.7917$, and $4.7909$ bits, so the three runs land on the same
operating point \rev{within $0.001$ bits}.
The score varies more, at a three-seed mean of $70.10$ with a standard
deviation of $0.92$ against $71.09$ at the reported seed, while mIoU moves by
less, from $0.7433$ to $0.7396$ and $0.7347$.
What the seed changes is therefore the score at a fixed budget rather than the
budget itself.
\rev{Over the same three seeds, precision-only, top-tail, and absolute regret average $69.49$, $70.68$, and $68.71$ $\mathcal{J}\&\mathcal{F}$ and $0.7327$, $0.7375$, and $0.7365$ mIoU, against $70.10$ and $0.7392$ for Ours.
Ours is above precision-only on both benchmarks at every seed, and differences in $\mathcal{J}\&\mathcal{F}$ among the regret variants lie within the seed spread.}
That spread is wide enough that a one-point difference between two nearby
configurations at a single seed does not order them, which is why the objective
comparisons in this work are read on candidate-level statistics over a fixed
unit manifest, where every configuration is scored on the same units.

The controller settings behave differently, because they move the budget rather
than the score at a fixed budget.
Halving the controller learning rate lands the profile at $5.376$ bits and
$77.05$ $\mathcal{J}\&\mathcal{F}$, and starting from $8$ bits instead of $6$
lands it at $6.416$ bits and $75.67$, so both reach a higher score by paying for
more precision.
Doubling the learning rate diverges.
\looseness=-1 These are knobs that select an operating point along the accuracy-precision
trade-off rather than settings that improve the reported one, and across the
neighborhood we tried around the default the profile returns to the same
low-bit region.

\subsection{Training Loss Diagnostics}
\label{subsec:supp_loss}
\begin{figure*}[t]
    \centering
    \includegraphics[width=\linewidth]{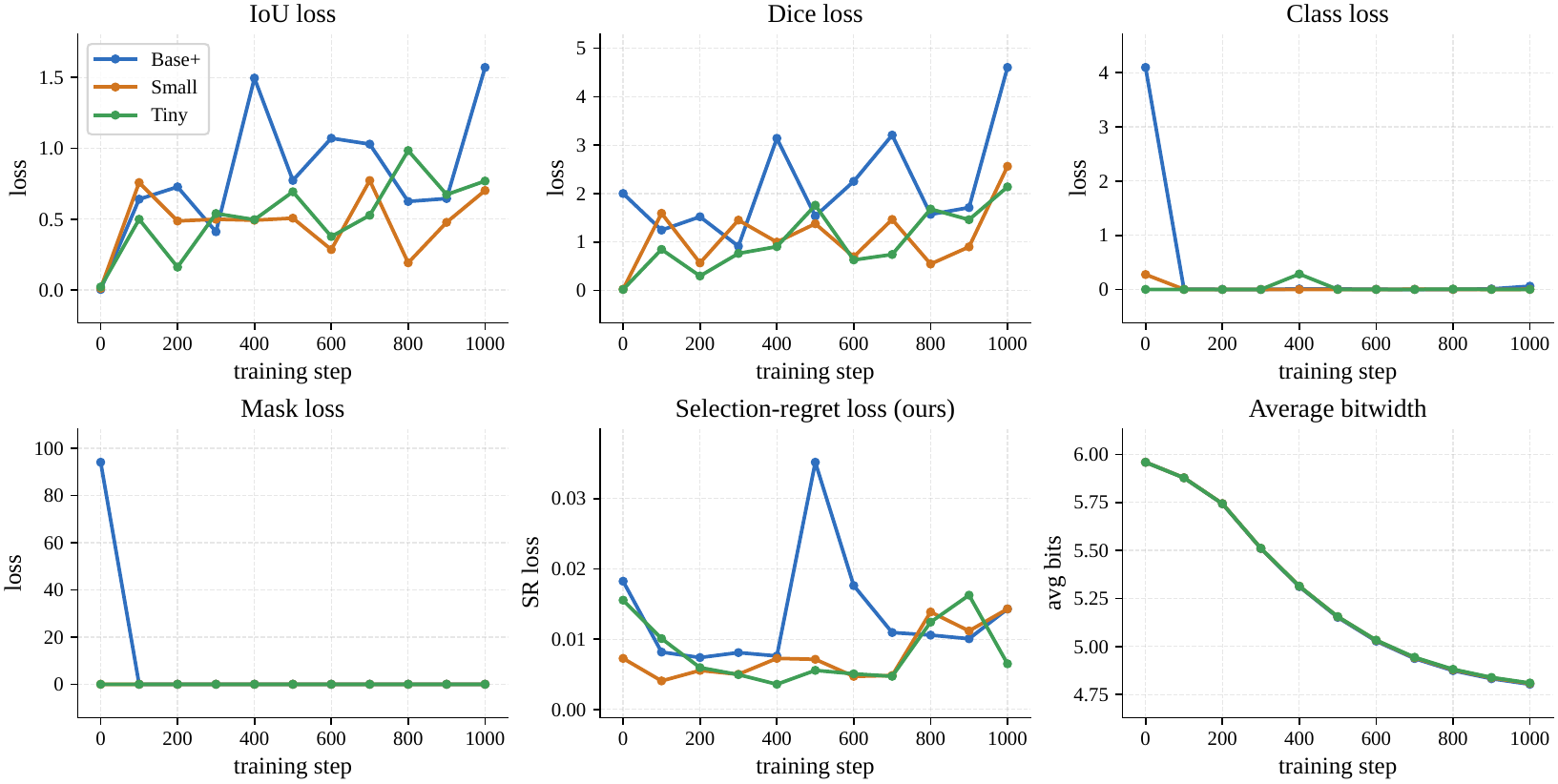}
    \caption{Training curves for Base+, Small, and Tiny under the reported
    objective.}
    \label{fig:loss_taskonly}
\end{figure*}

To complement the precision-profile diagnostics above, we provide the training
curves of the reported setting at all three scales.
They show that the objective and the precision controller optimize together
without either destabilizing the other.
The curves keep the controller stabilization devices fixed.
We do not introduce separate no-clamp or no-EMA curves here, because the goal
of this subsection is to establish stable convergence under one fixed
controller setting.

Figure~\ref{fig:loss_taskonly} puts the four segmentation terms, the regret
term, and the average bitwidth on the same step axis, one panel each and in
that order.
The segmentation terms settle early and stay bounded, the regret term stays
small and does not grow as the profile moves, and the bitwidth descends from the
uniform 6-bit initialization and flattens near the reported operating point.
Nothing in the objective asks for that descent, and it happens while the task
terms are stable rather than at their expense.

\begingroup\revtable
\subsection{Held-Out Selection Diagnostic}
\label{subsec:supp_heldout}

\rev{The units of Table~\ref{tab:selection_cost} come from training videos.
We ran the same instrumented diagnostic on the full SA-V test split, with the first-frame mask prompt of Table~\ref{tab:main}, and scored every checkpoint on the same 22,091 units (Table~\ref{tab:supp_heldout}).
On held-out videos the objective raises hard selection accuracy, and the candidate statistics do not change measurably.
The restricted variant passes the regret gradient only to the predicted-IoU head tensors and their bit controllers and leaves the segmentation loss unchanged.
It reaches $69.25$ SA-V $\mathcal{J}\&\mathcal{F}$ and $0.7393$ COCO mIoU at $4.792$ bits, and on the units of Table~\ref{tab:sr_probe} it keeps most of the candidate movement of the full objective.
On held-out videos it does not change selection accuracy, and the full objective exceeds it.}
\endgroup

\section{Baseline Adaptation Details}

\subsection{Protocol Parity Checklist}

For the local comparisons, we standardize the starting checkpoint and the
evaluation harness whenever the method permits it.
All locally rerun methods use the official SAM 2 checkpoint of the same scale
and are evaluated with the same COCO / SA-V protocol defined above via the
shared evaluation wrapper.
What differs is the adaptation path before evaluation.
Fixed-precision QAT fine-tunes under the task loss at a width we set, our own
runs add the regret term to that loss and let the controller place precision,
PTQ performs calibration-only quantization, and HAWQv2 and MixQSAM estimate
static layerwise allocations before export.
Q-SAM2 and MixQSAM2 are handled separately as quoted external references rather
than local reruns.

\subsection{HAWQv2 and MixQSAM Adaptation Details}
\label{subsec:supp_mpq_adapt}
\begin{table}[t]
\centering
\caption{Base+ comparisons (external results quoted). Estimated bit-cost is $b_wb_a/32^2$ using weight/activation bits (ours: $4.79$ each), without operation-count weighting.}
\label{tab:qsam2_alpq_final}

\small
\setlength{\tabcolsep}{4pt}
\renewcommand{\arraystretch}{1.05}
\begin{tabular}{llcccc}
\toprule
Method & Bitwidth & $\mathcal{J}\&\mathcal{F}\uparrow$ & mIoU$\uparrow$ & Est. bit-cost ratio$\downarrow$ & Train \\
\midrule
SAM 2.1 & FP32 & 77.7 & 0.7568 & $1\times$ & -- \\
\midrule
\multirow{2}{*}{Q-SAM2} & W2A4 & 64.3 & 0.4940 & $1/128$ & $<35$h \\
 & W2A2 & 58.3 & 0.4210 & $1/256$ & $<35$h \\
MixQSAM2 & Avg-4 & 50.3 & -- & -- & -- \\
\midrule
\textbf{Ours} & 4.79 (avg) & \textbf{71.1} & \textbf{0.7433} & $1/45$ & \textbf{3h} \\
\bottomrule
\end{tabular}

\end{table}

\begin{table*}[t]
\centering
\caption{Adaptation of the HAWQv2 and MixQSAM baselines in the
matched-budget comparison.}
\label{tab:mpq_adaptation_details}

\small
\setlength{\tabcolsep}{4pt}
\renewcommand{\arraystretch}{1.08}
\begin{tabularx}{\textwidth}{@{}l X X@{}}
\toprule
Aspect & HAWQv2 adaptation & MixQSAM adaptation \\
\midrule
Starting point & Official pretrained SAM 2 checkpoint of the same scale as ours & Official pretrained SAM 2 checkpoint of the same scale as ours \\
Target layer scope & Conv / Linear modules under \path{image_encoder}, \path{memory_attention}, \path{memory_encoder}, \path{sam_mask_decoder}, \path{sam_prompt_encoder} & Same target scope \\
Probe regime & Single-frame initialization path only: \path{frame_idx=0}, \path{num_frames=1}, random point prompts, synthetic $1024 \times 1024$ image batches & Same single-frame initialization path, synthetic images and random point prompts \\
Probe metric & Hutchinson-estimated Hessian trace of a pseudo-target MSE objective, default \path{num_steps=8}, \path{num_hutchinson_samples=10} & KL-based perturbation importance from zeroing each layer output, plus adjacent-layer synergy, default \path{num_images=8} for both importance and synergy passes \\
Bit candidates & Integer candidates \{2,3,4,5,6,7,8\} & Integer candidates \{2,3,4,5,6,7,8\} \\
Budget matching & Greedy discrete allocation with checkpoint-based parameter counts and \path{target_avg_bit=4.8} & Synergy-aware integer optimization with checkpoint-based parameter counts and \path{target_avg_bit=4.8} \\
Export path & Allocation JSON $\rightarrow$ \path{layer_bits} metadata injection $\rightarrow$ fake-quant export & Same export path \\
Final evaluation & Same COCO / SA-V evaluation scripts and prompts as ours & Same COCO / SA-V evaluation scripts and prompts as ours \\
Operational limitation & Sensitivity is estimated without recurrent video rollout, so the memory state is never propagated over time during calibration & Importance / synergy are estimated without recurrent video rollout, so temporal error amplification in the memory pathway is not directly observed \\
\bottomrule
\end{tabularx}

\end{table*}

To reduce budget confounds, both HAWQv2 and MixQSAM are adapted to the same
parameter-weighted average bit target used in the main comparison table:
4.80 bits.
Operationally, both baselines start from the same official pretrained SAM 2
checkpoint as ours, compute a static layerwise importance signal, solve a
discrete allocation problem under the matched average-bit constraint, inject
the resulting \path{layer_bits} metadata into the checkpoint, and finally
export a fake-quantized model for evaluation with the common harness.
Table~\ref{tab:mpq_adaptation_details} summarizes the exact adaptation path.

Both baselines allocate precision from static calibration, which is the
property the comparison isolates.
Both probe scripts operate on a single-frame image path
(\path{frame_idx=0}, \path{num_frames=1}, \path{is_init_cond_frame=true})
with synthetic image / prompt batches, so they do not roll the recurrent
memory state forward over time.
They therefore estimate spatial sensitivity on the initialization frame, and
the failure that develops as precision errors feed back through SAM 2's memory
pathway over a propagated sequence is not visible to them at allocation time.
That is the concrete sense in which an allocation fixed from single-frame
statistics has no way to protect the path where the damage accumulates, and it
holds even though the exported models are then evaluated under the same COCO
and SA-V protocol as ours.

\rev{As a variant beyond the published procedures, we replace the synthetic calibration inputs of both baselines with SA-V training clips propagated through memory.
We use $8$ clips of $4$ frames, the clip length of our training, each prompted by the ground-truth mask on its first frame, and compute sensitivity and importance on the propagated frames.
The estimators, the 4.80-bit allocation, the export, and the evaluation scripts are unchanged.
\looseness=-1 On Base+, HAWQv2 then reaches $47.71$ SA-V $\mathcal{J}\&\mathcal{F}$ and $0.6970$ COCO mIoU, and MixQSAM $56.32$ and $0.7096$, against $71.09$ and $0.7433$ for ours.}

\subsection{Quoted External Comparisons}

Two methods in the main comparison table are \emph{quoted} from their papers rather than rerun here, and Table~\ref{tab:qsam2_alpq_final} collects them beside ours. Both should be read as external context rather than as protocol-matched entries.
We include them because they are the closest published SAM 2 quantization results.
The strict fairness comparisons in this work remain the locally rerun PTQ, fixed-QAT, HAWQv2, and MixQSAM baselines under the common subset and evaluation harness.

Q-SAM2 differs from our regime along the training axis.
It uses a dedicated calibration stage before QAT, a substantially larger portion of SA-1B and SA-V, multi-GPU training, and a much larger compute budget than the low-data profiling regime used here.
Concretely, we train on a single NVIDIA RTX A6000 48GB from 1{,}000 images and 100 videos, against the eight NVIDIA A100 80GB reported there.
Its reported budget is also tighter than ours, so the row situates our method against a published result at a lower precision rather than at a matched one.

MixQSAM2 differs along the model and coverage axes instead.
It reports the SAM 2 base model rather than the SAM 2.1 checkpoints every one of our rows uses, so the comparison crosses a backbone revision, and it publishes one scale only, which is why no Small or Tiny entry appears beside it.
It also reports the video metric without a COCO counterpart or a compute figure, so those columns stay empty for that row.
\looseness=-1 Its average-4-bit setting is close to our operating point in budget, making it the nearest published point on that axis and the reason we keep it despite both mismatches.

\section{Additional Qualitative Results}

We provide additional qualitative examples for both the image and the video settings.
For the image examples we sample images from SA-1B and prompt each model with points taken from the provided annotation mask, one point for the single-point figures and one, three, and five points for the multi-point figures.
For the video examples we follow the semi-supervised VOS protocol, supplying only the first-frame ground-truth mask as the prompt and propagating the full sequence without any further interaction.
Within each page every method shares the same crop and the same overlay, so the visible differences arise from the quantization method and not from the visualization.
Each page crops to the prompted object and dims the surrounding context so that the predicted mask stays legible at print size.

\subsection{Single-Point Prompt Images}

\begin{figure*}[tp]
    \centering
    \includegraphics[width=\linewidth]{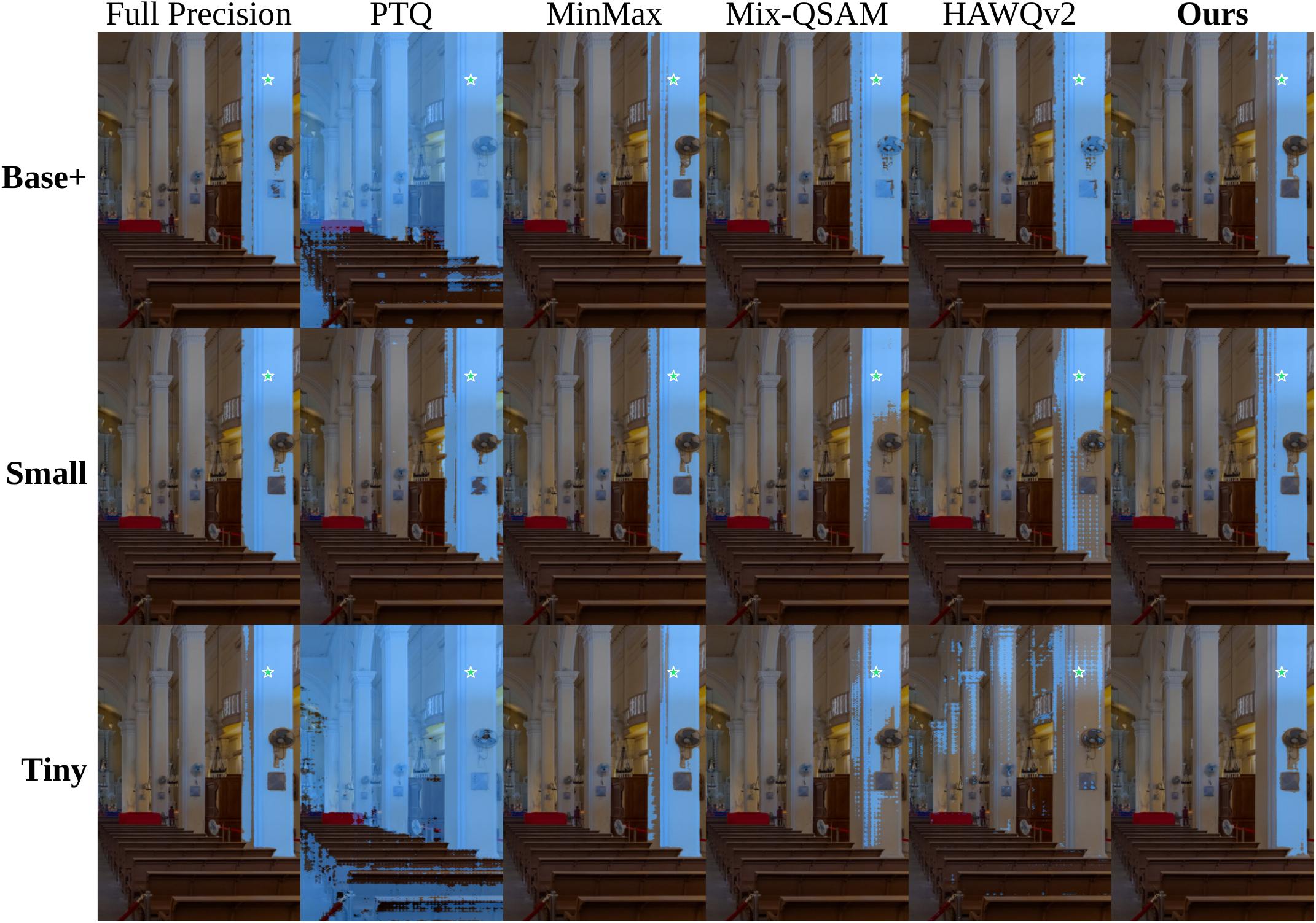}
    \caption{Qualitative comparison across scales and baselines under a single-point prompt.}
    \label{fig:qual_single_point_1}
\end{figure*}

\begin{figure*}[tp]
    \centering
    \includegraphics[width=\linewidth]{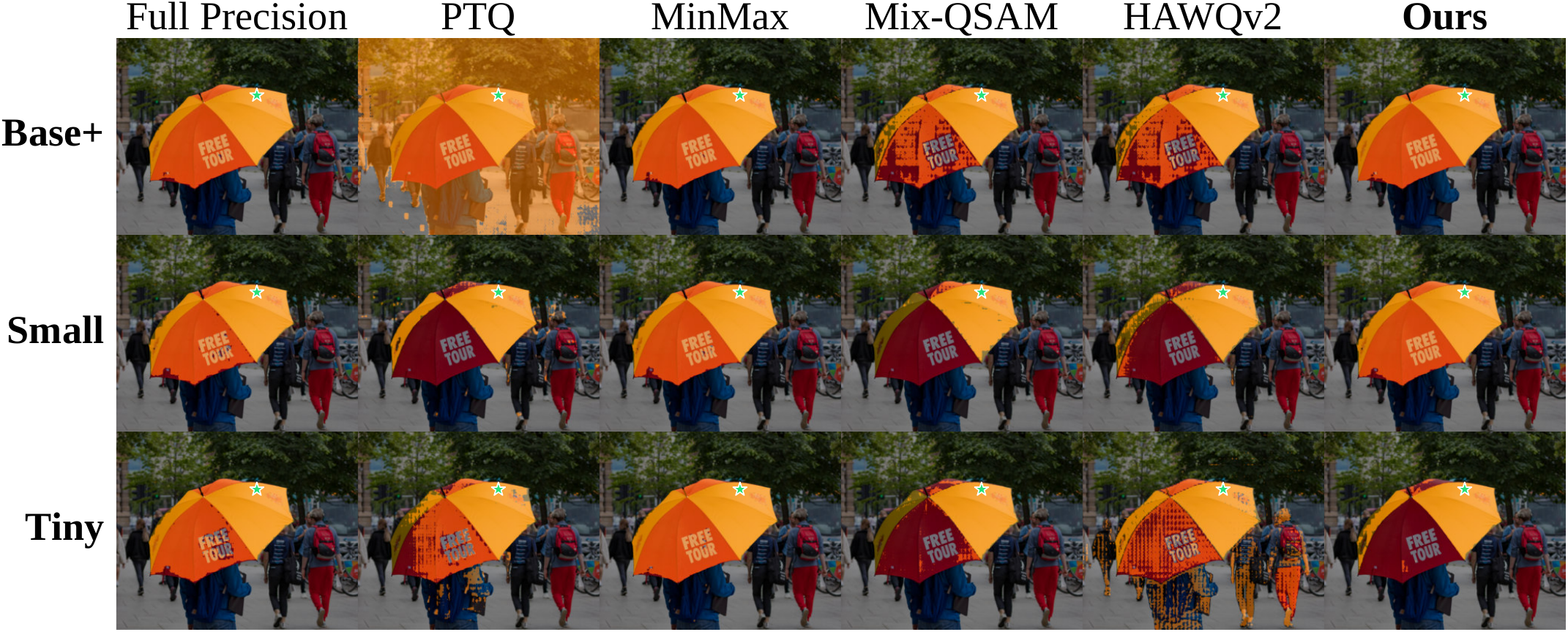}
    \caption{Qualitative comparison across scales and baselines under a single-point prompt.}
    \label{fig:qual_single_point_2}
\end{figure*}

\begin{figure*}[tp]
    \centering
    \includegraphics[width=0.9\linewidth]{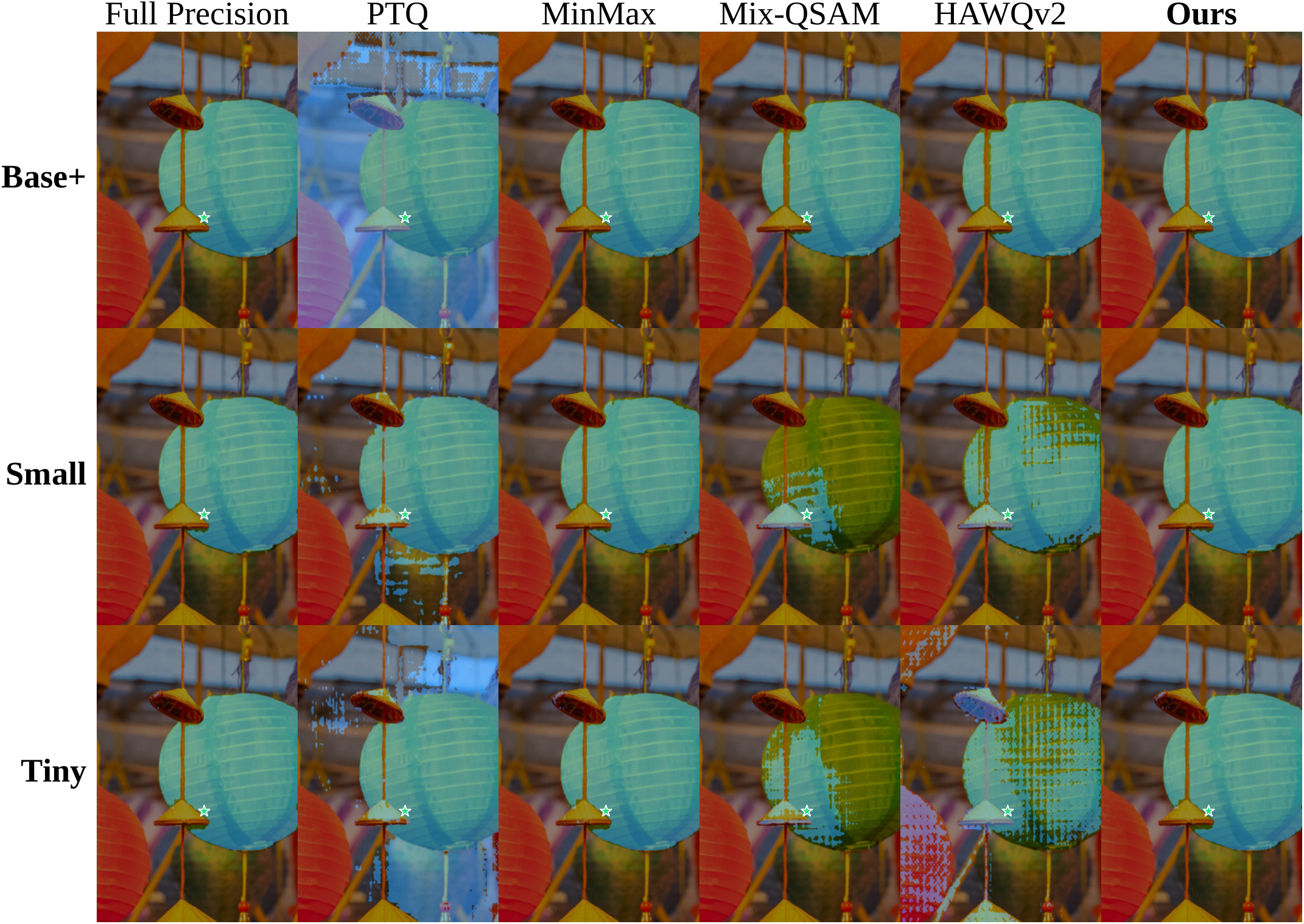}
    \caption{Qualitative comparison across scales and baselines under a single-point prompt.}
    \label{fig:qual_single_point_3}
\end{figure*}

Figure~\ref{fig:qual_single_point_1}, Figure~\ref{fig:qual_single_point_2}, and Figure~\ref{fig:qual_single_point_3} compare the learned profile against the full-precision model and the four baseline methods across the Base+, Small, and Tiny scales under a single-point prompt.
Uniform post-training quantization (PTQ, W4) degrades the most, flooding the scene with a large false-positive region or losing the object, which is visible as the mask spreading across the background in every example.
Fixed-precision MinMax QAT and the calibration-allocated MixQSAM and HAWQv2 recover the object at Base+ but grow unstable at the smaller scales, where they leak past the boundary or break into speckled fragments.
This is clearest on the repeated columns of the church interior in Figure~\ref{fig:qual_single_point_1}, where the smaller-scale baselines scatter along the repetitive structure, and on the printed umbrella of Figure~\ref{fig:qual_single_point_2} and the hanging paper lantern of Figure~\ref{fig:qual_single_point_3}.
The learned profile instead follows the object boundary cleanly at every scale and stays close to the full-precision prediction, at an average precision of 4.79 bits.

\subsection{Multi-Point Prompt Robustness}

\begin{figure*}[tp]
    \centering
    \includegraphics[width=0.92\linewidth]{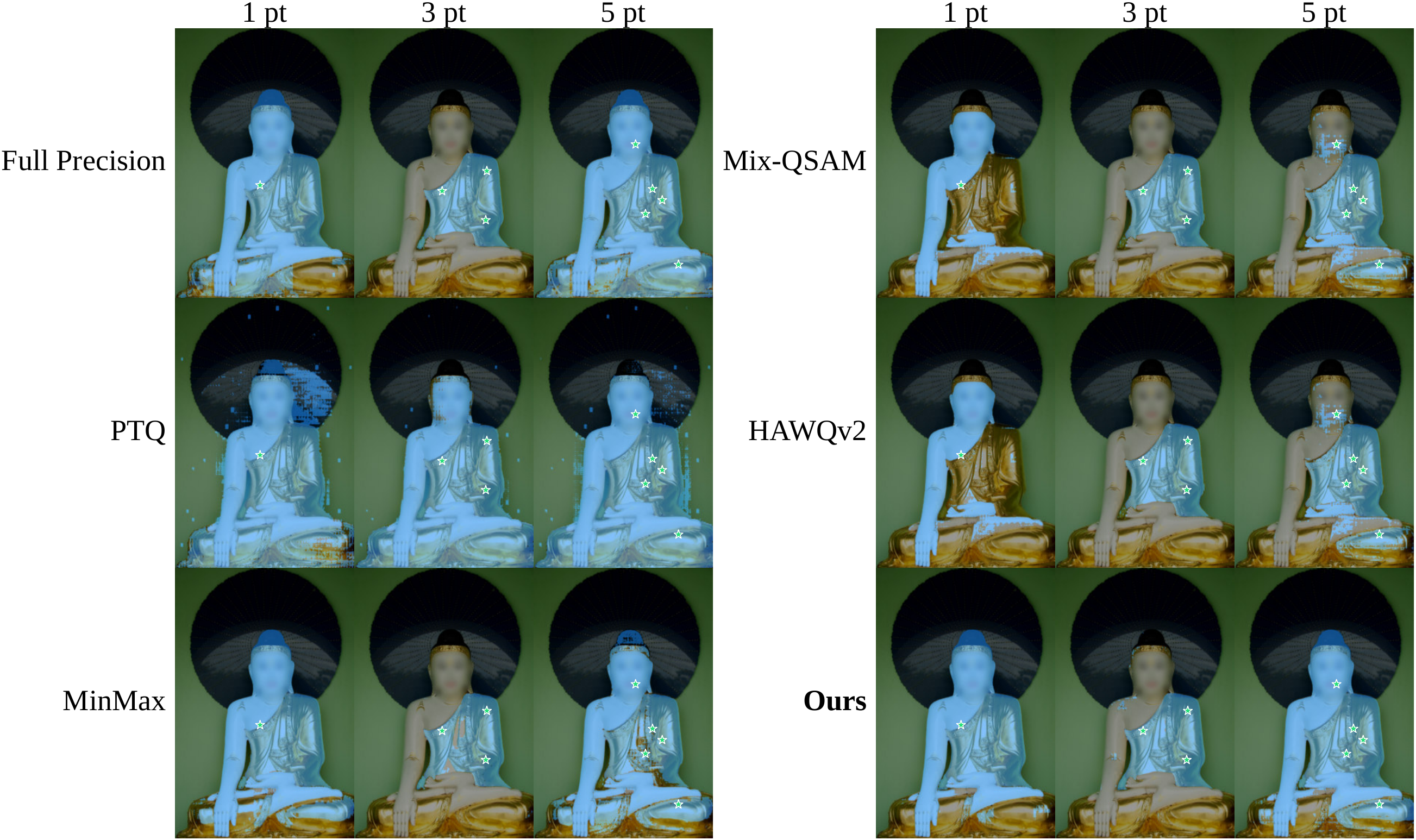}
    \caption{Qualitative comparison on Base+ under 1, 3, and 5 point prompts.}
    \label{fig:qual_multi_point_1}
\end{figure*}

\begin{figure*}[tp]
    \centering
    \includegraphics[width=0.92\linewidth]{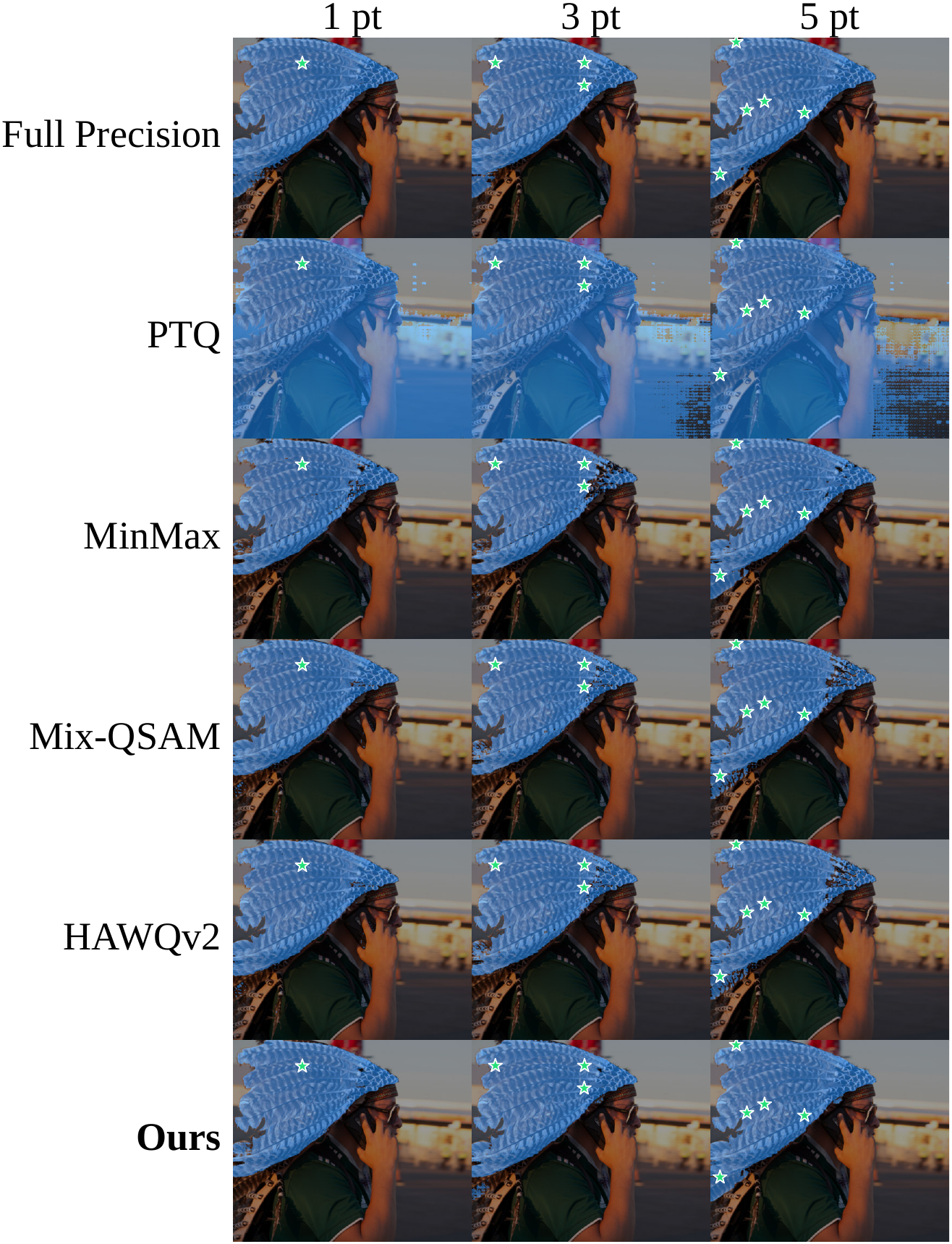}
    \caption{Qualitative comparison on Base+ under 1, 3, and 5 point prompts.}
    \label{fig:qual_multi_point_2}
\end{figure*}

Figure~\ref{fig:qual_multi_point_1} and Figure~\ref{fig:qual_multi_point_2} show how the segmentation responds as one, three, and five prompt points are supplied, on a seated Buddha statue and on a patterned headdress.
Under a single point the quantized baselines already diverge, with PTQ producing a heavily corrupted mask and the remaining baselines recovering only part of the object, such as the missed lower robe of the Buddha in Figure~\ref{fig:qual_multi_point_1}.
As more points are added the baselines recover progressively more of the object, yet they keep speckled boundaries and leak onto the background at the smaller point counts.
The learned profile produces a stable mask at every point count and refines cleanly toward the full-precision prediction as points are added.

\subsection{Video Qualitative Sequences}

\begin{figure*}[tp]
    \centering
    \includegraphics[width=\linewidth]{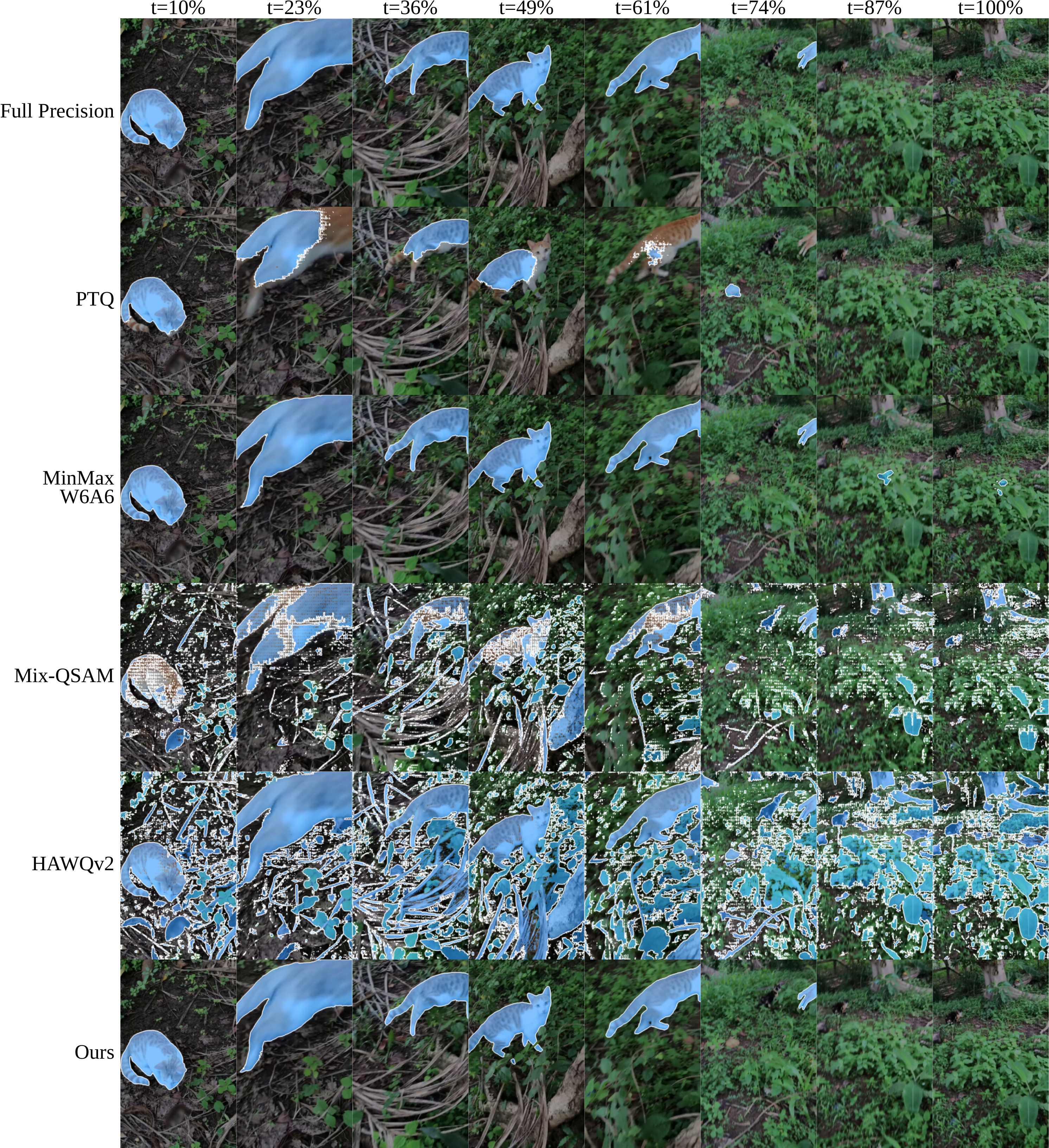}
    \caption{Qualitative comparison on an SA-V sequence under first-frame mask prompting.}
    \label{fig:qual_video_1}
\end{figure*}

\begin{figure*}[tp]
    \centering
    \includegraphics[width=\linewidth]{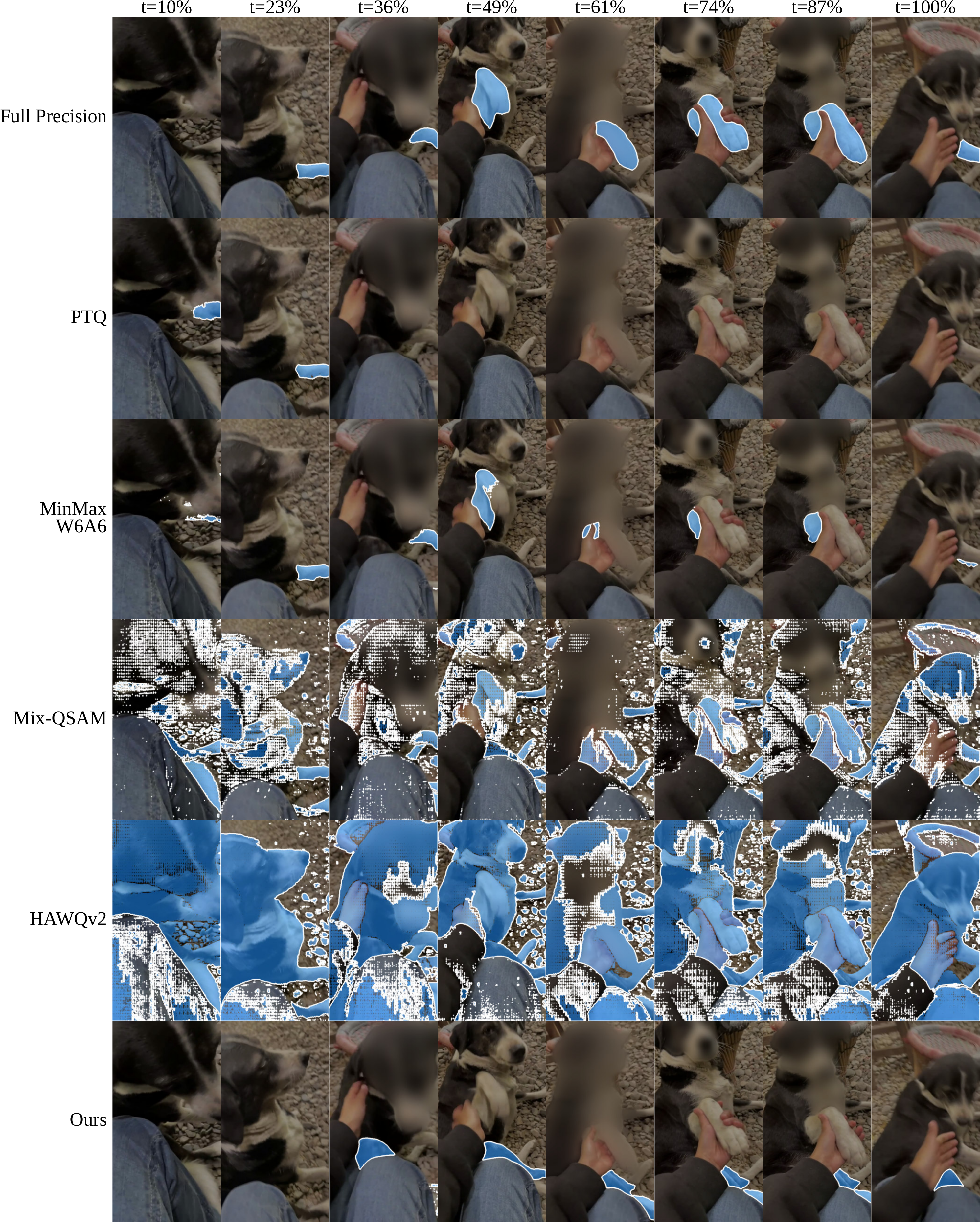}
    \caption{Qualitative comparison on an SA-V sequence under first-frame mask prompting.}
    \label{fig:qual_video_2}
\end{figure*}

Figure~\ref{fig:qual_video_1} and Figure~\ref{fig:qual_video_2} show the temporal behavior on two SA-V sequences, each prompted only by the first-frame ground-truth mask and then propagated without further interaction, with the columns sampled at fixed fractions of the sequence from $t{=}10\%$ to $t{=}100\%$.
Because each propagated frame is resolved by a comparison among candidates and the selected mask is written into the memory that conditions the later frames, an early error carries into every frame after it.
This is visible in the baselines as the sequence advances, where PTQ loses the object, MixQSAM and HAWQv2 flood large parts of the frame, and MinMax tracks only intermittently, as in the later columns of Figure~\ref{fig:qual_video_2}.
The learned profile keeps a stable mask across the whole sequence and stays close to the full-precision prediction, at an average precision of 4.79 bits.

\end{document}